\documentclass[10pt]{wlscirep}
\usepackage[utf8]{inputenc}
\usepackage[T1]{fontenc}
\usepackage{amsmath}
\usepackage{enumitem}
\usepackage{url}
\usepackage{etoolbox}
\makeatletter
\patchcmd{\@maketitle}{\textbf\\\theabstract}%
  {\leavevmode\par\theabstract\par}{}{\PackageError{abstract}{Unexpected abstract layout}{}}
\makeatother

\DeclareCaptionFont{tightleading}{\fontsize{10}{11.25}\selectfont}
\DeclareCaptionLabelFormat{continuedfigure}{#1~#2 (continued)}
\newcommand{\mname}{\texttt{Cryomni}}

\title{\mname: Cryo-EM Foundation Model Using Self-Supervised Learning}

\author[1,+]{Yi Yang}
\author[2,+]{Yuanyuan Zhang}
\author[1]{Peng Sun}
\author[3,*]{Guojun Qi}
\author[4,*]{Xiao Wang}
\author[1,*]{Tianfan Fu}
\affil[1]{State Key Laboratory for Novel Software Technology at Nanjing University, School of Computer Science, Nanjing University, Nanjing, 210094, China}
\affil[2]{Purdue University, West Lafayette, 47907, USA}
\affil[3]{Westlake University, Hangzhou, 310024, China}
\affil[4]{University of Washington, Seattle, 98195, USA}

\affil[*]{guojunq@gmail.com, xiaowang20140001@gmail.com, futianfan@nju.edu.cn}

\affil[+]{These authors contributed equally to this work}

\begin{abstract} 
Cryo-electron microscopy (cryo-EM) density maps provide a common source of three-dimensional structural information for structure detection and automated model building, but most deep learning methods are developed for a specific downstream task or modeling workflow.
How well representations learned from experimental density maps transfer across these tasks remains unclear.
Here we present \mname, a cryo-EM foundation model that learns transferable representations of molecular structure directly from experimental density maps.
\mname\ was pretrained using self-supervised 3D masked autoencoding on approximately 22,000 experimental cryo-EM maps with reported resolutions of 1--10~\AA{}.
The pretrained model captures local density patterns and their broader structural context, supporting a range of downstream tasks through task-specific fine-tuning.
First, \mname\ improved the detection of atoms, amino acids, protein secondary structures and DNA/RNA density.
Second, integrating \mname\ into established \emph{de novo} modeling workflows improved the accuracy of protein backbone tracing and the precision of base assignments in DNA and RNA.
Finally, \mname\ enabled more accurate placement of individual subunits during template-based assembly of protein complexes.
Together, these findings demonstrate how self-supervised learning can harness the growing archive of experimental cryo-EM maps to advance automated structure determination across molecular scales.

\end{abstract}
\begin{document}

\flushbottom
\maketitle
\thispagestyle{empty}

\section*{Introduction}

The three-dimensional structure of biological macromolecules underpins a wide range of cellular processes, including enzyme catalysis, signal transduction and gene regulation~\cite{laskowski2008understanding}. 
Resolving these structures is therefore essential for elucidating molecular mechanisms and increasingly informs structure-guided therapeutic discovery~\cite{vallat2024structural,cebi2024cryoem}. 
Among experimental methods for structure determination, cryo-electron microscopy (cryo-EM) has become particularly powerful for proteins, nucleic acids and their assemblies. 
Advances in detector technology~\cite{li2013electron}, specimen preparation~\cite{passmore2016specimen}, and computational image processing and reconstruction algorithms~\cite{scheres2012relion,punjani2017cryosparc,zivanov2018new} now enable near-atomic resolution reconstruction of large, heterogeneous and conformationally dynamic complexes, including systems that remain challenging to characterize by X-ray crystallography or nuclear magnetic resonance spectroscopy~\cite{kuhlbrandt2014resolution,nakane2020single,yip2020atomic}. 
Beyond enabling the determination of individual structures, these advances have transformed cryo-EM into a rapidly expanding source of 3D structural data spanning diverse molecular systems and resolution regimes~\cite{wwpdb2024emdb}, while increasingly capturing discrete and continuous conformational states of dynamic macromolecules~\cite{punjani20233dflex}. 
This growing volume and diversity of structural data create a need for computational methods that can systematically extract and exploit information encoded in these volumes. 
Computational approaches support cryo-EM map interpretation through map postprocessing, denoising and density enhancement~\cite{sanchez2021deepemhancer,he2023improvement}, as well as voxelwise segmentation and structural detection~\cite{wang2021detecting}. Other methods use density information to automatically build models of proteins~\cite{pfab2021deeptracer,terashi2024deepmainmast,jamali2024automated}, nucleic acids~\cite{wang2023cryoread} and macromolecular complexes~\cite{wang2024diffmodeler}, or assess agreement between maps and models~\cite{terashi2022residue}.
 
Although many of these tasks rely on common structural features of cryo-EM density maps, most computational methods are optimized for individual applications~\cite{giri2024cryo2structdata}.
The structural information shared across these tasks provides a basis for learning transferable representations of experimental density.
In natural language processing~\cite{devlin2019bert,brown2020language,bommasani2021opportunities}, computer vision~\cite{dosovitskiy2020image,he2022masked} and protein science~\cite{rives2021biological,lin2023evolutionary},
foundation models learn such representations through large-scale self-supervised pretraining, followed by adaptation to specific downstream tasks.
Recent studies have extended this approach to cryo-EM map restoration and enhancement.
CryoFM~\cite{zhou2024cryofm} learns a generative prior over biomolecular density maps through flow matching and uses posterior sampling for density restoration and reconstruction.
CryoLVM~\cite{fu2026cryolvm} uses a joint embedding predictive architecture to learn structural representations for map sharpening, resolution enhancement and missing-wedge restoration.
Beyond map restoration and enhancement, it remains unclear whether a single pretrained encoder can support structural interpretation across molecular scales, from detecting individual atoms and amino acids to building molecular models and assembling protein complexes.

Here we introduce \mname, a foundation model for structure detection and automated molecular model building from cryo-EM maps.
We pretrain \mname\ on approximately 22,000 experimental cryo-EM maps from the Electron Microscopy Data Bank (EMDB)~\cite{wwpdb2024emdb}, spanning reported resolutions from 1 to 10~\AA{} and covering a broad range of proteins, nucleic acids and macromolecular assemblies.
Through self-supervised 3D masked autoencoding~\cite{he2022masked,tang2022self}, \mname\ learns to reconstruct masked regions from the surrounding density.
To capture both local density patterns and their spatial relationships, we combine voxel-level reconstruction and 3D structural similarity losses with a patch-level contrastive loss~\cite{oord2018representation}.
We subsequently fine-tune the pretrained encoder for structure detection and integrate it into established workflows for \emph{de novo} modeling of proteins and nucleic acids and template-based assembly of protein complexes.

Across 40 protein maps at 2.5--5.0~\AA{}, \mname\ outperforms Emap2sf~\cite{terashi2024deepmainmast} in atom and amino acid detection.
On 18 lower-resolution maps (5--10~\AA{}), \mname\ also identifies protein secondary structures and DNA/RNA density more accurately than Emap2sec+~\cite{wang2021detecting}.
These improvements extend to automated model building.
For \emph{de novo} structure modeling, integrating \mname\ into CryoREAD~\cite{wang2023cryoread} increases mean overall nucleotide sequence precision from 46.3\% to 55.5\%, while its integration into ModelAngelo~\cite{jamali2024automated} reduces median protein backbone RMSD from 0.510 to 0.398~\AA{}.
For template-based protein complex assembly, \mname\ improves the mean TM-score of DiffModeler~\cite{wang2024diffmodeler} from 0.910 to 0.934.
Together, \mname\ serves as a foundation model for structural analysis from cryo-EM maps, delivering general representations for various downstream applications. 

\section*{Results}

\subsection*{\mname\ learns 3D representations of cryo-EM maps through self-supervised pretraining}

We pretrained \mname\ to reconstruct masked regions of experimental cryo-EM maps from the surrounding density (Fig.~\ref{fig:main}a).
Each input volume comprised $64 \times 64 \times 64$ voxels, with 75\% of its 3D patches randomly masked.
A lightweight reconstruction head predicted the missing density from features extracted by the encoder.
To recover both individual voxel values and local density patterns, we combined the mean squared error (MSE) loss on masked voxels with a 3D structural similarity (SSIM) loss~\cite{wang2004image}.
We also used a patch-level contrastive loss (InfoNCE)~\cite{oord2018representation} to encourage consistent representations at corresponding positions in the masked and unmasked inputs.
Of the approximately 26,000 experimental cryo-EM maps spanning resolutions of 1--10~\AA{} (Extended Data Fig.~\ref{fig:pretrain_resolution}), we used approximately 22,000 for pretraining and 4,000 for validation.

On the validation maps, \mname\ achieved an MSE of 0.00125 on masked voxels and a 3D SSIM score of 0.884.
For a qualitative assessment of local density reconstruction, we examined the 6.0~\AA{} cryo-EM map of the katanin hexamer in its ring conformation (\mbox{PDB-5WCB}, Fig.~\ref{fig:main}b).
In the enlarged region, masking left only disconnected fragments of a prominent arch of density.
\mname\ restored the continuity and curvature of the arch while preserving the opening beneath it.
Superimposing the two maps revealed close agreement between the reconstructed and experimental contours throughout this region.
Extended Data Fig.~\ref{fig:pretrain_reconstruction} shows this reconstruction alongside two additional examples.

To assess how well the representations learned through masked reconstruction transferred to structural interpretation, we fine-tuned \mname\ for atom and amino acid detection, protein secondary structure classification and DNA/RNA detection (Fig.~\ref{fig:main}c).
For automated model building, we integrated the same pretrained encoder into established workflows for \emph{de novo} modeling of nucleic acids and proteins and for template-based assembly of protein complexes.

\subsection*{\mname\ improves structure detection in cryo-EM maps}

Detecting structural features is a key step in interpreting cryo-EM maps~\cite{pfab2021deeptracer}.
The positions of C$\alpha$ and other atoms guide backbone tracing, while amino acid predictions help align the protein sequence to the traced backbone.
At a broader scale, the spatial distribution of protein secondary structures and nucleic acid density reveals the overall architecture of molecular complexes.
To evaluate \mname\ at both scales, we used two complementary benchmarks.
The Emap2sf benchmark~\cite{terashi2024deepmainmast} comprised 40 protein-only maps at resolutions of 2.5--5.0~\AA{} for atom and amino acid detection.
The Emap2sec+ benchmark~\cite{wang2021detecting} comprised 18 experimental maps of protein--nucleic acid complexes at resolutions of 5--10~\AA{}, with annotations for coil, $\beta$-strand, $\alpha$-helix and DNA/RNA.

Across the 40 protein maps, \mname\ ranked first among the four methods evaluated~\cite{jamali2024automated,su2026cryoatom} for C$\alpha$ localization, with a mean F1 score of 0.858 (Fig.~\ref{fig:detection}a and Extended Data Fig.~\ref{fig:detection_extended}a).
Compared with Emap2sf, \mname\ increased mean micro-averaged F1 for atom detection from 0.393 to 0.497 and mean foreground F1 for amino acid detection from 0.475 to 0.484 (Fig.~\ref{fig:detection}b).
\mname\ also achieved higher macro-averaged intersection over union (IoU) than Emap2sf on 31~of~the~40~maps for atom detection and on 30 for amino acid detection (Extended Data Fig.~\ref{fig:detection_extended}b,c).
Mean IoU improved for all six atom classes and 17 of the 20 amino acids (Extended Data Fig.~\ref{fig:detection_extended}d,e).

To illustrate how \mname\ and Emap2sf differed in C$\alpha$ localization and amino acid assignment, we examined two protein segments from the Emap2sf benchmark.
The first lies in the extracellular domain of the zebrafish $\alpha$1 glycine receptor, a pentameric ion channel that mediates inhibitory synaptic transmission~\cite{du2015glycine}.
In the 3.9~\AA{} cryo-EM map of the glycine-bound receptor (\mbox{PDB-3JAE}, Fig.~\ref{fig:detection}e), we focused on a $\beta$-hairpin within one of the two $\beta$-sheets that form the core of this domain.
Both methods localized many of the C$\alpha$ atoms along the longer strand, but \mname\ recovered several positions that Emap2sf missed around the turn connecting the two strands.
Of the 24 C$\alpha$ atoms in the hairpin, \mname\ correctly identified 18 (75\%), compared with 14 (58.3\%) for Emap2sf.

We assessed amino acid assignment in an $\alpha$-helix spanning residues 90--109 of SpoIIIAG, a component of the intercellular channel required for sporulation in \emph{Bacillus subtilis}.
In the 3.5~\AA{} cryo-EM structure (\mbox{PDB-5WC3}, Fig.~\ref{fig:detection}f), 30 identical subunits form a ring, with this helix in each subunit packing against a $\beta$-sheet of its neighbor~\cite{zeytuni2017near}.
Differences in amino acid assignment were particularly evident in the C-terminal half of the helix, where Emap2sf misidentified most residues, whereas \mname{}'s predictions closely matched the reference sequence.
For the helix as a whole, assignment accuracy increased from 15\% (3 of 20 residues) with Emap2sf to 70\% (14 of 20) with \mname.

As individual atoms and side chains become less distinguishable at lower resolutions, interpreting cryo-EM maps increasingly relies on identifying protein secondary structures and nucleic acid density.
Across the 18 protein--nucleic acid complexes, \mname\ achieved a mean voxel-level F1 of 0.845 for DNA/RNA detection, compared with 0.620 for Emap2sec+ and 0.751 for EM2NA~\cite{li2024automated} (Fig.~\ref{fig:detection}c).
\mname\ outperformed Emap2sec+ on 17 of the 18 maps and EM2NA on 14.
For protein secondary structure detection, \mname\ achieved higher mean voxel-level F1 scores than Emap2sec+ for all three classes, with gains of 5.6--7.4 percentage points (Extended Data Fig.~\ref{fig:ss_dnarna_extended}a).
Mean segment accuracy was higher for $\alpha$-helices by 13.1 percentage points but lower for coils and $\beta$-strands by 2.2 and 1.1 percentage points, respectively (Fig.~\ref{fig:detection}d).
Mean three-class assignment accuracy (Q3) was 0.597 for \mname\ and 0.534 for Emap2sec+.
When DNA/RNA was included as a fourth class, the corresponding mean Q4 scores were 0.628 and 0.552 (Extended Data Fig.~\ref{fig:ss_dnarna_extended}b).

In the 5.9~\AA{} map of the human spliceosomal C$^{*}$ complex~\cite{bertram2017cryo} (\mbox{PDB-5MQF}, Extended Data Fig.~\ref{fig:ss_dnarna_extended}c), \mname\ correctly identified coil and RNA density in two regions that Emap2sec+ had largely classified as $\beta$-strands.
At a lower resolution of 9.1~\AA{}, \mname\ also recovered $\alpha$-helical density that Emap2sec+ had missed on both sides of the \mbox{Cas1--Cas2--Csn2--DNA} filament~\cite{wilkinson2019structure} (\mbox{PDB-6QY3}, Extended Data Fig.~\ref{fig:ss_dnarna_extended}d).
F1 increased from 0.446 to 0.604 for DNA/RNA detection in the spliceosome and from 0.398 to 0.578 for $\alpha$-helix detection in the filament.

To assess the contribution of self-supervised pretraining, we compared \mname\ with the same architecture trained from random initialization (Scratch).
Across the 40 protein maps, mean macro IoU increased from 0.298 to 0.327 for atom detection and from 0.136 to 0.161 for amino acid detection, with improvements across all six atom classes and all 20 amino acids (Extended Data Fig.~\ref{fig:detection_pretraining}a,b).
On the 18 protein--nucleic acid maps, pretraining increased mean voxel-level F1 for DNA/RNA detection from 0.823 to 0.845 (Extended Data Fig.~\ref{fig:detection_pretraining}c).
Mean segment accuracy increased from 0.368 to 0.417 for coils and from 0.758 to 0.790 for $\alpha$-helices, but decreased from 0.840 to 0.667 for $\beta$-strands (Extended Data Fig.~\ref{fig:detection_pretraining}d).

\subsection*{\mname\ improves automated model building from cryo-EM maps}

To determine whether the gains in structure detection translated into more accurate molecular models, we integrated the pretrained \mname\ encoder into three established model-building workflows.
For \emph{de novo} modeling, we adapted \mname\ to predict nucleic acid structural features in CryoREAD~\cite{wang2023cryoread} and C$\alpha$ positions in ModelAngelo~\cite{jamali2024automated}.
In DiffModeler~\cite{wang2024diffmodeler}, features extracted by \mname\ guided backbone tracing to support the template-based assembly of protein complexes.
Keeping the subsequent modeling steps unchanged allowed us to assess how the initial predictions affected model completeness, sequence assignment and structural accuracy.

\paragraph{\mname\ improves DNA and RNA structure modeling}
CryoREAD~\cite{wang2023cryoread} uses predicted phosphate and sugar densities to trace the nucleic acid backbone and base probabilities to guide sequence assignment.
We replaced its initial prediction module with \mname\ and compared the resulting models with those generated by the original CryoREAD and EM2NA on 58 experimental cryo-EM maps spanning resolutions of 2.3--5.0~\AA{}.

For each map, overall sequence precision measured the accuracy of base assignments among valid modeled nucleotides, whereas overall sequence recall measured the percentage of reference nucleotides recovered with the correct base identity.
We also calculated matched precision and recall by restricting both evaluations to structurally matched nucleotides.

Matched precision and recall generally declined at coarser resolutions for all three methods, with \mname\ maintaining the highest fitted precision throughout the resolution range (Fig.~\ref{fig:cryoread_compare}a,b).
Compared with CryoREAD, \mname\ increased mean matched precision from 51.6\% to 59.3\% and mean matched recall from 53.3\% to 57.7\% (Extended Data Fig.~\ref{fig:cryoread_examples}a,b).
\mname\ also achieved the highest mean overall precision (55.5\%), followed by EM2NA (47.2\%) and CryoREAD (46.3\%).
Mean overall recall was 45.0\% for \mname, 48.5\% for EM2NA and 47.2\% for CryoREAD (Extended Data Fig.~\ref{fig:cryoread_examples}c,d).

\ifdim\dimexpr\pagegoal-\pagetotal\relax<5\baselineskip\newpage\fi
To compare \mname\ and CryoREAD, we selected a DNA complex to examine backbone placement and an RNA complex to examine base assignment.
Before transposon excision, the HzTransib transposase brings together the two ends of the transposon by recognizing their terminal inverted repeats~\cite{liu2019structures}.
In the 3.4~\AA{} cryo-EM structure of the pre-reaction complex (\mbox{PDB-6PQR}, Fig.~\ref{fig:cryoread_compare}c), these ends are represented by two DNA duplexes bound to the HzTransib dimer.
\mname\ closely followed the reference backbone along both duplexes, whereas deviations in the CryoREAD model were particularly pronounced along the right-hand duplex, where the mean backbone deviation reached 4~\AA{} or more at several nucleotide positions.
The backbone RMSD decreased from 3.77~\AA{} with CryoREAD to 1.91~\AA{} with \mname.

For RNA base assignment, we examined U5 small nuclear RNA (snRNA), which helps align exons during pre-mRNA splicing~\cite{nguyen2016cryo}.
In the 3.7~\AA{} cryo-EM structure of the foot region of the yeast U4/U6.U5 tri-snRNP (\mbox{PDB-5GAM}, Fig.~\ref{fig:cryoread_compare}d), the folding of U5 snRNA brings two segments separated in sequence (nucleotides 82--91 and 103--112) into close spatial proximity.
Near the center of the enlarged region, two guanines lie side by side in the reference structure, an arrangement reproduced by \mname\ but absent from the CryoREAD model.
Across the two segments, \mname\ correctly assigned all 20 bases, whereas CryoREAD correctly assigned 12 (60\%).

We assessed the contribution of self-supervised pretraining by comparing \mname\ with the same architecture trained from random initialization (Scratch).
Among structurally matched nucleotides, pretraining increased mean precision from 51.2\% to 59.3\% and mean recall from 53.1\% to 57.7\%.
Precision improved on 54 of the 58 maps and recall on 49 (Extended Data Fig.~\ref{fig:cryoread_examples}a,b).
These improvements extended to the overall sequence metrics, with mean precision increasing from 45.7\% to 55.5\% and mean recall from 43.6\% to 45.0\% (Extended Data Fig.~\ref{fig:cryoread_examples}c,d).

\paragraph{\mname\ improves protein model building}
{\emergencystretch=2em For \emph{de novo} protein modeling, we replaced the initial C$\alpha$ predictor in \mbox{ModelAngelo}~\cite{jamali2024automated} with \mname.
The predicted C$\alpha$ positions serve as nodes in a molecular graph, which a graph neural network (GNN)~\cite{scarselli2008graph} uses to refine residue positions and orientations and estimate amino acid probabilities at each site.
ModelAngelo uses these probabilities to construct hidden Markov model (HMM) profiles for sequence assignment~\cite{mistry2013challenges,krogh1994hidden,eddy2011accelerated}.\par}

Across the 27 cryo-EM maps in the ModelAngelo benchmark, \mname\ reduced median backbone RMSD from 0.510 to 0.398~\AA{} and increased mean residue precision from 91.0\% to 97.2\% (Fig.~\ref{fig:modelangelo_compare}a,b).
We evaluated amino acid assignment among structurally matched residues (sequence match) and across all reference residues (sequence coverage).
Sequence match reached at least 95\% on 25 maps with \mname\ and 21 with ModelAngelo (Fig.~\ref{fig:modelangelo_compare}c).
Mean sequence coverage increased from 66.8\% with ModelAngelo to 69.6\% with \mname\ (Extended Data Fig.~\ref{fig:modelangelo_extended}d).

To compare backbone tracing and amino acid assignment by \mname\ and ModelAngelo, we selected three structures from the ModelAngelo benchmark.
The first two capture distinct regions of the mitochondrial ATP synthase dimer from \textit{Trypanosoma brucei}~\cite{gahura2022ancestral}.
In the 2.7~\AA{} map of the membrane region (\mbox{PDB-8AP7}, Fig.~\ref{fig:modelangelo_compare}d), the ATPEG4 subunit (chain r) lies among closely packed transmembrane helices near the dimer interface.
\mname\ placed 61 of its 62 C$\alpha$ atoms within 3~\AA{} of their reference positions, whereas ModelAngelo recovered none within this distance.
The difference in backbone recovery extended beyond chain r.
Although both methods correctly assigned 99.9\% of structurally matched residues, sequence coverage reached 95.7\% with \mname\ and 22.9\% with ModelAngelo.

The peripheral stalk of the same ATP synthase connects the membrane region to the catalytic head and accommodates conformational changes during rotation~\cite{gahura2022ancestral}.
In the 3.7~\AA{} map of the peripheral stalk (\mbox{PDB-8AP8}, Fig.~\ref{fig:modelangelo_compare}e), we examined how accurately the two methods traced a $\beta$-hairpin and an adjacent $\alpha$-helix in the ATPTB3 subunit (chain g, residues 215--246).
ModelAngelo recovered the $\alpha$-helix but left a gap at Ile225 and Ser226 within the $\beta$-hairpin.
\mname\ reconstructed a continuous backbone spanning all 32 residues and more closely followed the reference structure at the 30 positions matched by both methods, reducing C$\alpha$ RMSD from 0.71 to 0.43~\AA{}.

To examine amino acid assignment along a backbone traced by both methods, we turned to the Flock House virus proto-crown, which assembles from viral protein A before RNA replication begins~\cite{zhan2023nodavirus}.
In the 3.1~\AA{} map (\mbox{PDB-8FMA}, Fig.~\ref{fig:modelangelo_compare}f), the two methods differed in their sequence assignments at the N terminus of an $\alpha$-helix in the RNA capping domain of protein A (chain H, residues 95--115).
ModelAngelo assigned Ser and Gly to the first two positions and left the third unmatched.
\mname\ correctly identified the initial Val--Ser--Gly sequence and assigned all 21 residues correctly, compared with 18~for~ModelAngelo.

We compared \mname\ with the same architecture trained from random initialization (Scratch) to assess the contribution of pretraining to protein model building.
Pretraining improved sequence match on all 27 maps, raising the mean from 89.2\% to 98.0\% (Fig.~\ref{fig:modelangelo_compare}c).
Mean sequence coverage increased from 63.6\% to 69.6\% (Extended Data Fig.~\ref{fig:modelangelo_extended}d).
Pretraining also improved backbone tracing, reducing median backbone RMSD from 0.418 to 0.398~\AA{} and increasing mean residue precision from 94.1\% to 97.2\% (Fig.~\ref{fig:modelangelo_compare}a,b).

\ifdim\dimexpr\pagegoal-\pagetotal\relax<7\baselineskip\newpage\fi
\paragraph{\mname\ improves protein complex assembly}
For template-based assembly, DiffModeler~\cite{wang2024diffmodeler} fits models of individual protein chains to the backbone density predicted from a cryo-EM map.
We used features from the pretrained \mname\ encoder to guide this prediction while retaining the original fitting and assembly procedures.
We compared the two approaches on 19 maps from the DiffModeler benchmark (5.5--8.3~\AA{}) for which reliable AlphaFold~2 models~\cite{jumper2021highly} were available~for~all~chains.

\mname\ achieved higher TM-scores than DiffModeler for 13 of the 19 complexes, with the mean increasing from 0.910 to 0.934.
Mean RMSD decreased from 3.96 to 3.71~\AA{} (Fig.~\ref{fig:diffmodeler_compare}a), while the mean alignment ratio increased from 95.5\% to 96.9\% (Extended Data Fig.~\ref{fig:diffmodeler_extended}a).
Mean sequence identity increased from 91.6\% to 94.6\% among aligned residues (SeqID, Extended Data Fig.~\ref{fig:diffmodeler_extended}b) and from 87.8\% to 91.8\% across all reference residues (overall SeqID, Fig.~\ref{fig:diffmodeler_compare}a).
The fitted TM-score curves diverged towards the lower-resolution end of the benchmark (Fig.~\ref{fig:diffmodeler_compare}b).

To compare how \mname\ and DiffModeler positioned and oriented individual chains, we selected two complexes from the DiffModeler benchmark.
The lowest-resolution map in our comparison (8.3~\AA{}) depicts the outer ring of the \textit{Salmonella} type III secretion needle complex (\mbox{PDB-2Y9K}, Fig.~\ref{fig:diffmodeler_compare}c).
The ring comprises 15 copies of the secretin InvG arranged around a central channel~\cite{schraidt2011three}.
At this resolution, the repetitive arrangement of identical subunits makes it difficult to position individual chains accurately.
Both methods recovered the overall shape of the ring, but their assemblies differed along its lower edge.
In the two highlighted regions, several segments in the DiffModeler assembly deviated by at least 12~\AA{} from their reference positions, whereas \mname\ placed the corresponding segments closer to the reference structure.
For the ring as a whole, the alignment ratio increased from 84.2\% to 100\% and the TM-score from 0.771 to 0.949.

Conformational flexibility presented a different challenge in the archaeal PAN--proteasome.
A hexameric ATPase caps the barrel-shaped 20S core particle, with three flexible coiled coils projecting from the cap.
These coiled coils adopt different orientations across conformational states, resulting in locally less well-resolved density~\cite{majumder2019cryo}.
In the 6.95~\AA{} map of the complex in state~4 (\mbox{PDB-6HEC}, Fig.~\ref{fig:diffmodeler_compare}d), \mname\ reproduced the outward tilt of the highlighted helix more closely than DiffModeler (upper circle).
Differences were also apparent within the 20S core (lower circle), where several segments in the DiffModeler assembly deviated by at least 12~\AA{} from their reference positions.
In the corresponding region of the \mname\ model, the predominantly blue and cyan segments indicate deviations below 4~\AA{}.
\mname\ achieved a higher TM-score (0.959 versus 0.931) and alignment ratio (98.5\% versus 95.7\%) than DiffModeler for the full 34-chain complex.

To assess the contribution of pretraining to complex assembly, we compared \mname\ with the same architecture trained from random initialization (Scratch).
Pretraining improved TM-scores for 13 of the 19 complexes, raising the mean from 0.892 to 0.934.
Mean RMSD decreased from 4.20 to 3.71~\AA{}, while mean overall SeqID increased from 85.9\% to 91.8\% (Fig.~\ref{fig:diffmodeler_compare}a).
The mean alignment ratio also increased from 93.4\% to 96.9\% (Extended Data Fig.~\ref{fig:diffmodeler_extended}a).

\section*{Discussion}

\mname\ demonstrates that self-supervised pretraining on experimental cryo-EM maps can yield transferable representations of molecular structure. Previous studies, including CryoFM~\cite{zhou2024cryofm} and CryoLVM~\cite{fu2026cryolvm}, have explored the use of learned density representations for map restoration and enhancement. Our work extends this line of research to structural interpretation and automated model building. Through task-specific fine-tuning, we adapted the same pretrained encoder to detect structural features at multiple scales, build protein and nucleic acid models \emph{de novo}, and assemble protein complexes from~structural~templates.

The transferability of these representations may stem in part from masked density reconstruction, which encourages the encoder to learn how local structural features relate to their surroundings. Inferring missing density requires the model to capture the shape and continuity of features that extend across masked regions. Comparisons with the same architectures trained from random initialization showed that the benefits of pretraining extended beyond the initial detection of these features to subsequent stages of molecular model building. In ModelAngelo, for example, \mname\ supplied only the initial C$\alpha$ positions, yet pretraining also improved amino acid assignment in the final models. In DiffModeler, using the pretrained encoder to guide backbone density prediction improved the placement of individual chains within protein complexes.

Although the initial interpretation of a density map can influence the final molecular model, the emerging structure can also provide valuable information for interpreting the map. In poorly resolved regions, several backbone paths or subunit orientations may be consistent with the observed density. Chain connectivity, molecular geometry and contacts within and between subunits can help distinguish among these alternatives. In our current adaptations of CryoREAD, ModelAngelo and DiffModeler, however, structural information acquired during model building is not fed back to \mname, limiting its ability to refine local predictions in light of the broader molecular architecture.

Learning joint representations of experimental density, molecular sequences and three-dimensional structures offers a way to incorporate such feedback into cryo-EM structure determination. In an iterative workflow, structural constraints from a partially built model could help resolve ambiguities in local density, with the revised interpretation of the map guiding further model refinement. Greater reliance on sequence and structural priors also makes it important to assess how strongly the experimental density supports individual features of the resulting model. As a foundation model for cryo-EM, \mname\ provides a starting point for integrating map interpretation, molecular model building and validation.

\clearpage
\begingroup
\makeatletter
\setlength{\@fptop}{0pt plus 0.45fil}
\makeatother
\begin{figure}[p]
\centering
\includegraphics[width=0.98\linewidth]{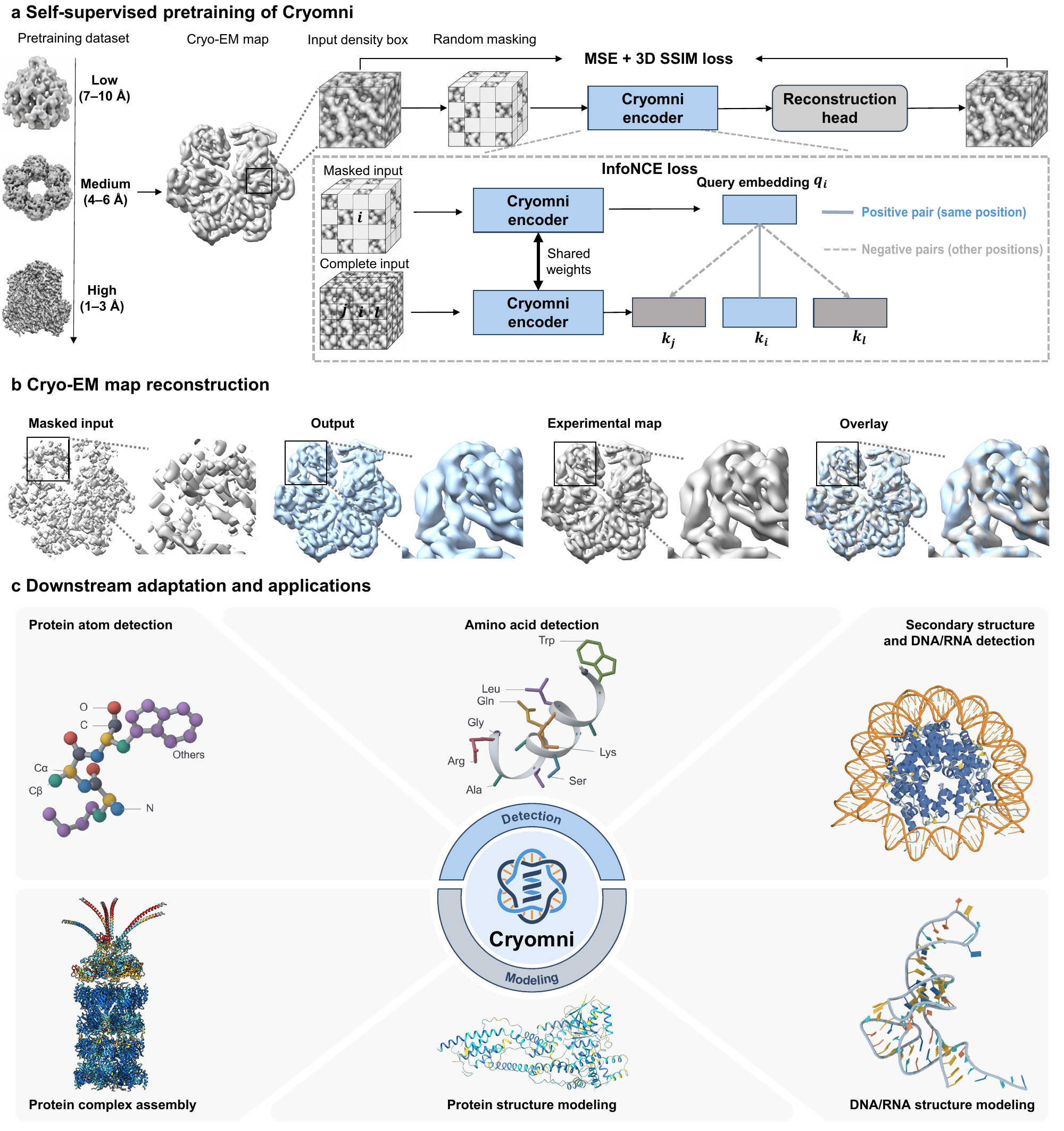}
\caption{\textbf{Self-supervised pretraining and downstream applications of \mname.}
\textbf{a,} \mname\ was pretrained on experimental cryo-EM maps from the Electron Microscopy Data Bank (EMDB)~\cite{wwpdb2024emdb} with reported resolutions of 1--10~\AA{}.
In each density box, 75\% of the patches were randomly masked, and \mname\ was trained to reconstruct the missing density.
The reconstruction loss combined mean squared error (MSE) and 3D structural similarity (SSIM) terms.
The InfoNCE loss (inset) encouraged feature consistency at corresponding positions in the masked and complete inputs.
\textbf{b,} Reconstruction of masked cryo-EM density. From left to right, the four views show the masked input, the \mname\ reconstruction (blue), the experimental density (gray) and their overlay. Enlarged views of the same boxed region show how closely the reconstructed density follows the contours of the experimental density.
\textbf{c,} Downstream applications of \mname\ in structure detection and modeling. The top row illustrates protein atom type prediction (left), amino acid type prediction (middle) and the detection of protein secondary structure and DNA/RNA density (right). The bottom row illustrates template-based protein complex assembly (left), \emph{de novo} protein structure modeling (middle) and \emph{de novo} DNA/RNA structure modeling (right).}
\label{fig:main}
\end{figure}
\clearpage

\begin{figure}[p]
\centering
\captionsetup{skip=9pt,font=tightleading}
\includegraphics[trim=0 10bp 0 9bp,clip,width=0.885\linewidth]{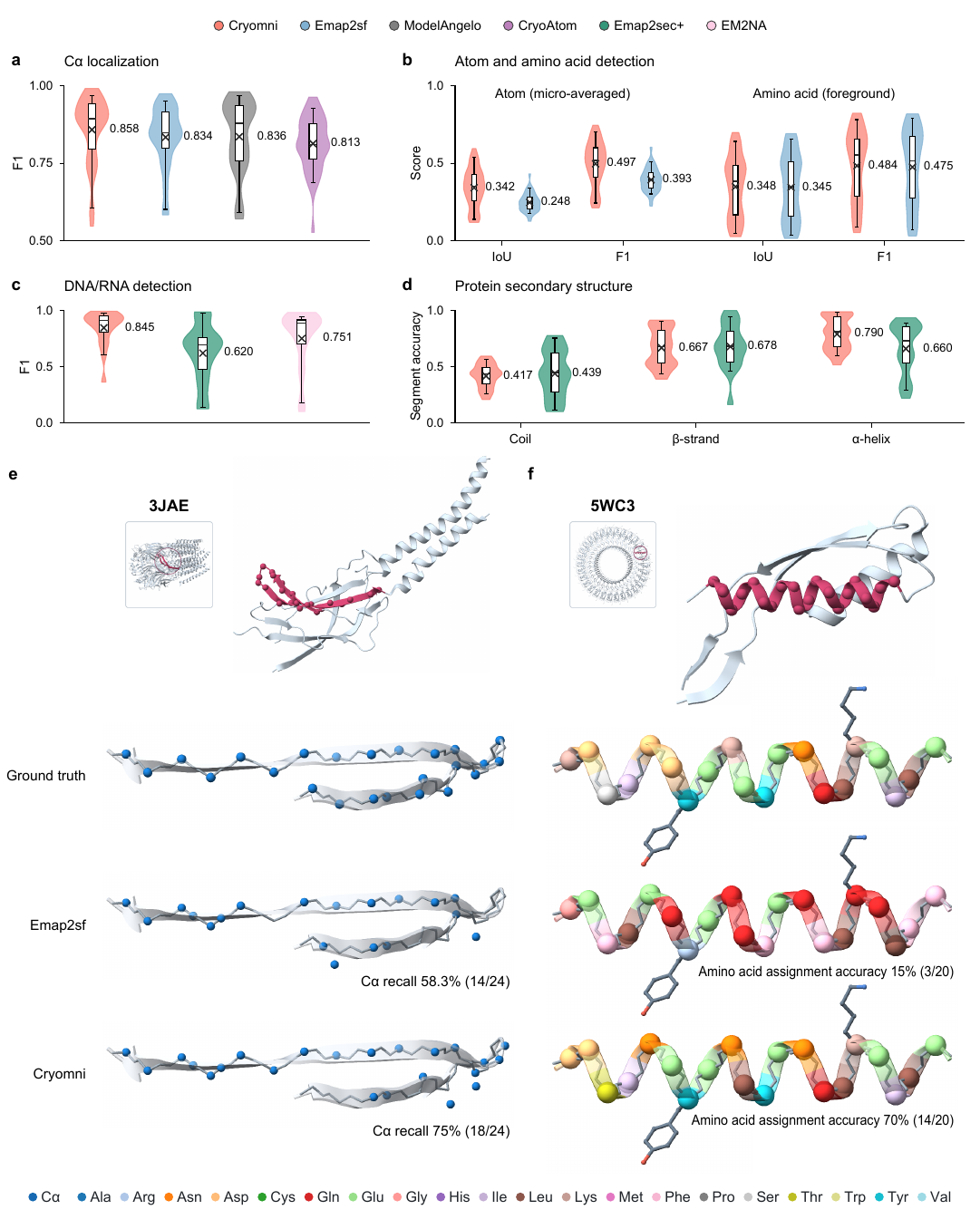}
\caption{\textbf{\mname\ improves structure detection in cryo-EM maps.}
\textbf{a,} F1 for C$\alpha$ localization in 40 protein maps (2.5--5.0~\AA{}) with a 3~\AA{} matching cutoff.
\textbf{b,} Micro-averaged IoU and F1 across six atom classes (left) and foreground IoU and F1 with all 20 amino acid types grouped into a single class (right) on the same 40 maps.
\textbf{c,} Voxel F1 for DNA/RNA detection on 18 protein--nucleic acid maps (5--10~\AA{}).
\textbf{d,} Segment accuracy for coil, $\beta$-strand and $\alpha$-helix (18, 17 and 18 maps, respectively).
In \textbf{a--d}, violins show per-map scores, boxes span the interquartile range and center lines mark medians. Whiskers reach the outermost observations within the 5th--95th percentiles. Crosses and labels show means.
\textbf{e,f,} Magenta marks the 3JAE $\beta$-hairpin (\textbf{e}) and 5WC3 $\alpha$-helix (\textbf{f}). Rows show the reference, Emap2sf and \mname\ (top to bottom). In \textbf{e}, blue spheres in the prediction rows mark reference atomic sites classified as C$\alpha$. Percentages indicate the fraction of the 24 reference C$\alpha$ atoms correctly identified. In \textbf{f}, percentages indicate assignment accuracy for 20 residues (colored by type). \mname\ correctly identified Tyr96 and Lys105 (sticks), which Emap2sf assigned as Arg and Gln, respectively.}
\label{fig:detection}
\end{figure}
\clearpage

\begin{figure}[p]
\centering
\includegraphics[width=\linewidth]{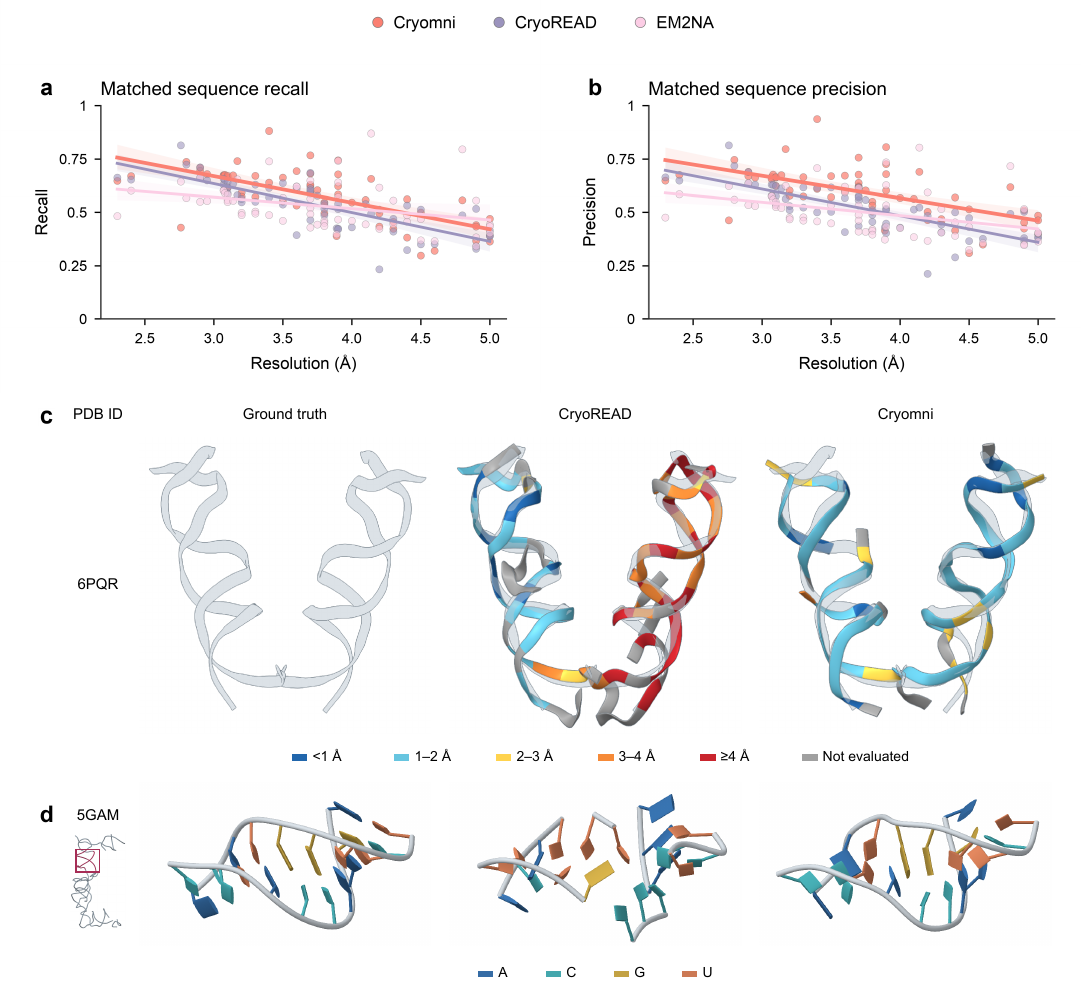}
\caption{\textbf{\mname\ improves DNA and RNA structure modeling.}
\textbf{a,b,} Sequence recall (\textbf{a}) and precision (\textbf{b}) for structurally matched nucleotides are plotted against map resolution across 58 cryo-EM maps (2.3--5.0~\AA{}). Points represent individual maps, and lines show linear fits for \mname, CryoREAD and EM2NA. Shaded bands indicate pointwise 95\% confidence intervals for the fitted means, estimated from 20,000 paired bootstrap resamples of the maps.
\textbf{c,} DNA backbone placement in the HzTransib pre-reaction complex (\mbox{PDB-6PQR}, \mbox{EMD-20452}). After rigid-body alignment to the reference, modeled nucleotides are colored by the mean distance between corresponding backbone atoms.
\textbf{d,} Base assignment in U5 snRNA from the yeast U4/U6.U5 tri-snRNP (\mbox{PDB-5GAM}, \mbox{EMD-8011}). The red box marks the enlarged region containing nucleotides 82--91 and 103--112 of chain U. Bases are colored by identity.
In \textbf{c,d}, columns show the reference structure and models built by CryoREAD and \mname\ from left to right.}
\label{fig:cryoread_compare}
\end{figure}
\clearpage

\begin{figure}[p]
\centering
\captionsetup{skip=9pt,font=tightleading}
\includegraphics[width=\linewidth]{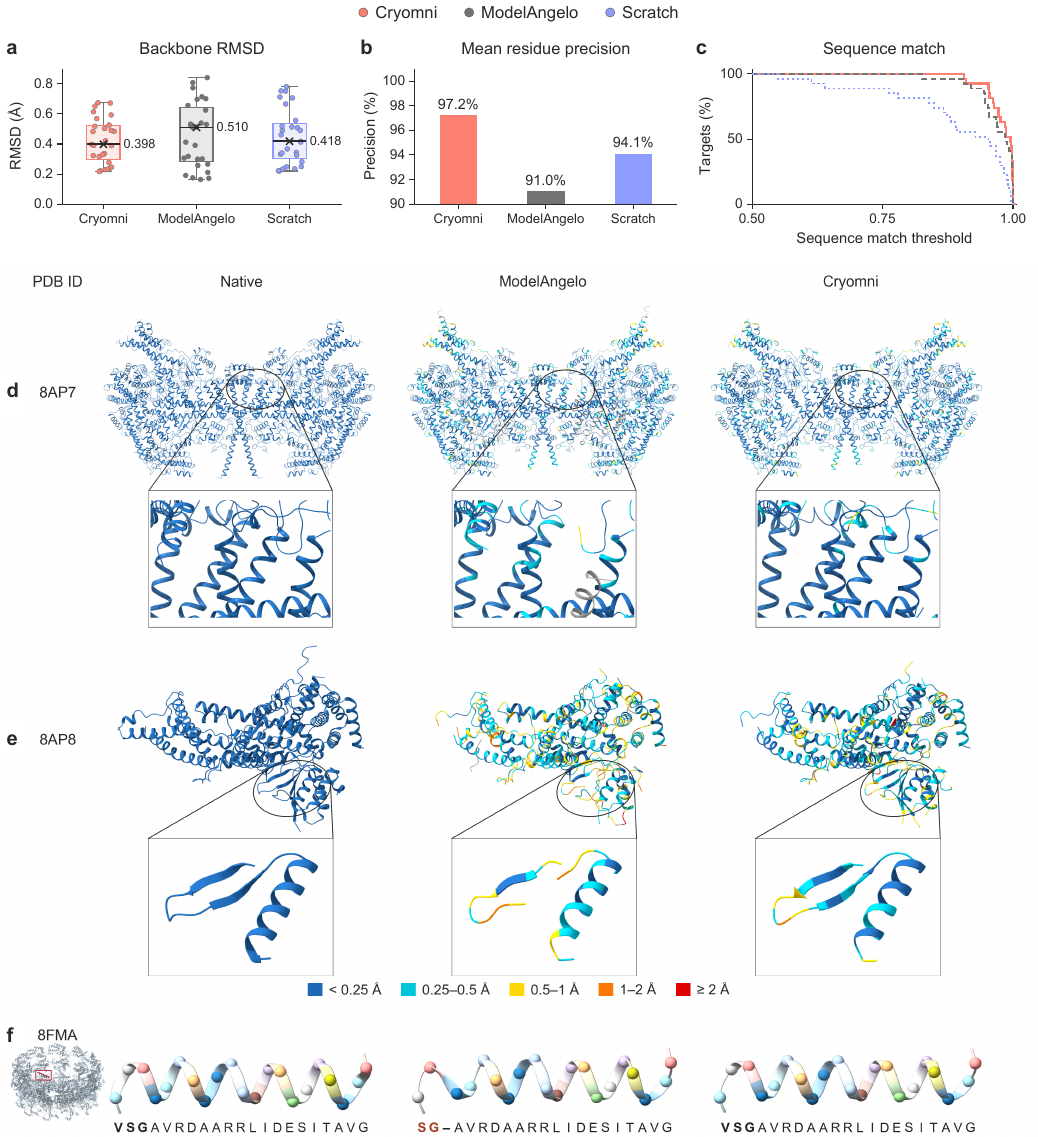}
\caption{\textbf{\mname\ improves backbone accuracy and sequence assignment in protein models.}
\textbf{a--c,} Comparison of \mname, ModelAngelo and \mname\ trained from random initialization (Scratch) on 27 cryo-EM maps.
\textbf{a,} Backbone RMSD. Points represent maps. Boxes span the interquartile range and whiskers the full range. Center lines, crosses and labels mark medians.
\textbf{b,} Mean residue precision.
\textbf{c,} Percentage of maps at or above each sequence match threshold.
\textbf{d,e,} Membrane region of the \textit{T.~brucei} ATP synthase dimer (\textbf{d}, \mbox{PDB-8AP7}, chain r) and peripheral stalk (\textbf{e}, \mbox{PDB-8AP8}, chain g, residues 215--246). Insets enlarge the circled regions. Models are colored by positional deviation from the reference.
\textbf{f,} Amino acid assignments in the Flock House virus proto-crown (\mbox{PDB-8FMA}, chain H, residues 95--115). Red letters indicate incorrect assignments and the dash marks an unmatched residue.
In \textbf{d--f}, columns show the reference structure (Native), ModelAngelo and \mname\ from left to right.}
\label{fig:modelangelo_compare}
\end{figure}
\clearpage

\begin{figure}[p]
\centering
\captionsetup{skip=9pt,font=tightleading}
\includegraphics[width=0.94\linewidth]{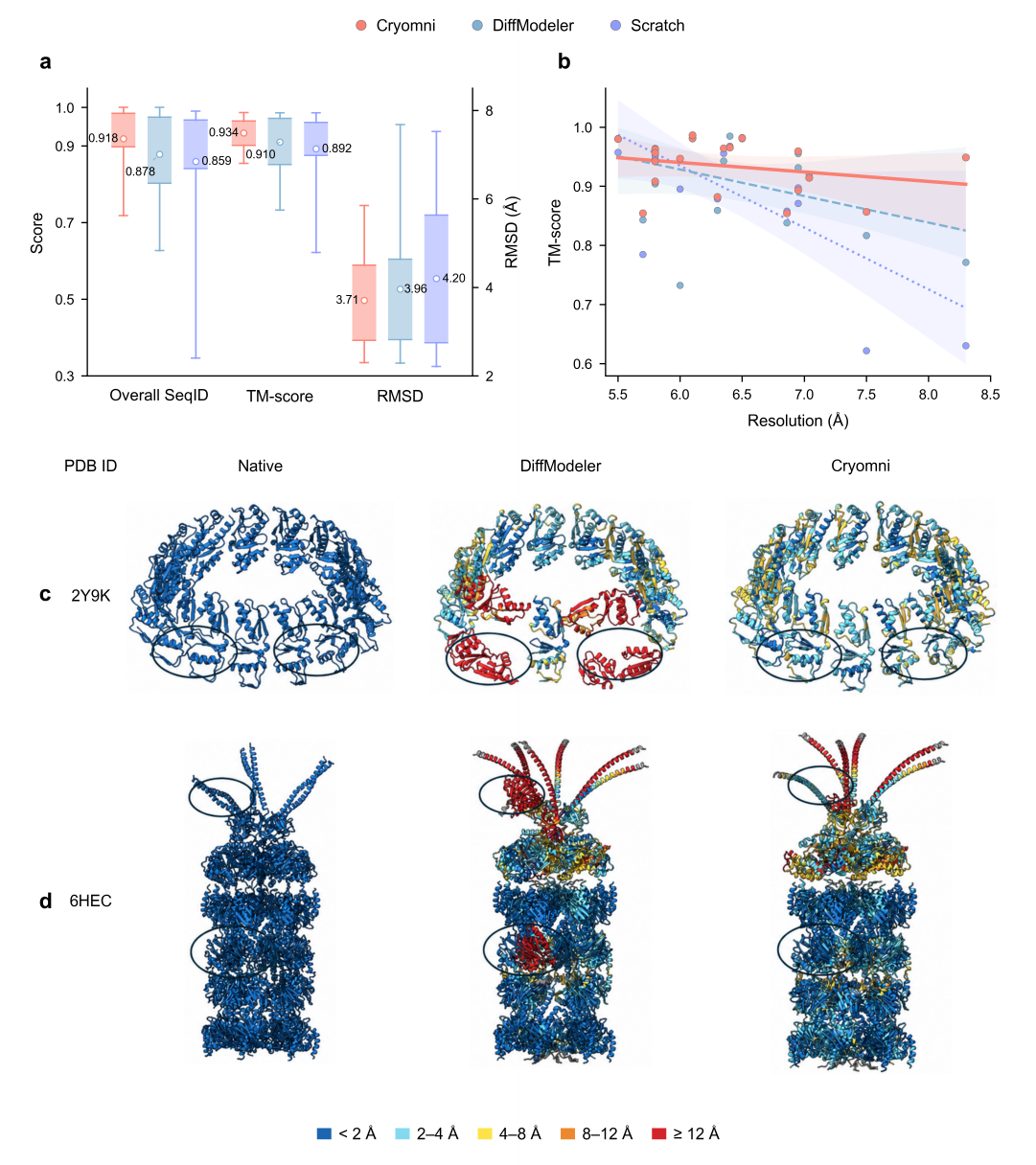}
\caption{\textbf{\mname\ improves protein complex assembly with DiffModeler.}
\textbf{a,b,} Comparison of \mname, DiffModeler and \mname\ trained from random initialization (Scratch) on 19 cryo-EM maps (5.5--8.3~\AA{}).
\textbf{a,} Overall SeqID and TM-score (left axis) and RMSD (right axis). Boxes span the interquartile range and whiskers the full range. White circles and labels indicate means.
\textbf{b,} TM-score versus map resolution. Points represent individual maps and lines show linear fits. Shaded bands indicate pointwise 95\% confidence intervals for the fitted means from 20,000 paired bootstrap resamples of the maps.
\textbf{c,} InvG ring of the \textit{Salmonella} needle complex (\mbox{PDB-2Y9K}, \mbox{EMD-1871}). Circles mark two regions along the lower edge of the ring.
\textbf{d,} Archaeal PAN--proteasome in state~4 (\mbox{PDB-6HEC}, \mbox{EMD-0215}). Circles mark a projecting helix in the ATPase cap and a region of the 20S core.
In \textbf{c,d}, columns show the reference structure (Native), DiffModeler and \mname\ from left to right. Predicted assemblies are colored by distance from the reference. Gray indicates unmatched segments.}
\label{fig:diffmodeler_compare}
\end{figure}
\clearpage
\endgroup

\section*{Acknowledgements}

Yi Yang, Peng Sun, and Tianfan Fu are supported by Young Scientists Fund (C) of the National Natural Science Foundation of China (Grant No.~62506154), the Fundamental Research Funds for the Central Universities and Nanjing University International Collaboration Initiative (Grant No.020214380129) and the ``111 Center'' (No.~B26023). 

\section*{Author contributions}

X.W., Y.Z. and Y.Y. conceived the experiments. Y.Y. and P.S. conducted the experiments. X.W., Y.Z., Y.Y., P.S. and T.F. analyzed the results. Y.Y., Y.Z., G.Q., T.F. and X.W. wrote the manuscript. All authors reviewed the manuscript.

\section*{Competing interests}

The authors declare no competing interests.

\section*{Correspondence}

Correspondence and requests for materials should be addressed to Guojun Qi, Xiao Wang or Tianfan Fu.

\section*{Methods}

\subsection*{Pretraining dataset}
We collected experimental cryo-EM density maps deposited in the Electron Microscopy Data Bank (EMDB)~\cite{wwpdb2024emdb} by April 2025 with reported resolutions ranging from 1.0 to 10.0~\AA{}. For maps with associated atomic models in the Protein Data Bank (PDB), we excluded those with sequences shorter than 20 residues or with models containing neither proteins nor nucleic acids. We excluded maps used in any of the five downstream tasks from both the pretraining and validation sets. After filtering, approximately 26,000 maps were retained and randomly divided into pretraining and validation sets of approximately 22,000 and 4,000 maps, respectively. The complete list of maps is provided in Supplementary Table~S1.

We first standardized the grid spacing of all cryo-EM maps to 1.0~\AA{} using trilinear interpolation where necessary. Density values in each map were scaled to the range 0--1 by min--max normalization, with negative values set to zero and normalized values above the 98th percentile clipped to 1. From each normalized map, we extracted overlapping boxes of \(64^3\) voxels using a stride of 32 voxels along each axis. To exclude nearly empty background regions, only boxes in which more than 0.1\% of the voxels exceeded the normalized contour threshold were retained. For maps without a positive contour threshold, the cutoff was set to zero. The resulting density boxes served as inputs for self-supervised reconstruction.

\subsection*{Benchmarking datasets for downstream tasks}
We evaluated \mname\ on five downstream benchmarks covering atom and amino acid detection, protein secondary structure and DNA/RNA detection, \emph{de novo} modeling of nucleic acids and proteins, and protein complex assembly. Details of the datasets are provided in Supplementary Tables~S2--S6.

\begin{itemize}[leftmargin=*]
\item \textbf{Atom and amino acid detection.} For this task, we used the Emap2sf benchmark~\cite{terashi2024deepmainmast}, which comprises protein-only \mbox{cryo-EM} maps at resolutions of 2.5--5.0~\AA{}. For each map, the cross-correlation coefficient and overlap score with the deposited structure both exceeded 0.65. We retained the original data split based on sequence similarity clustering, with 164 entries for training, 33 for validation and 40 for testing (Supplementary Table~S2). We applied the same map processing protocol to all three sets and evaluated performance at the map level.

\item \textbf{Protein secondary structure and DNA/RNA detection.} Similarly, we used the Emap2sec+ benchmark~\cite{wang2021detecting} for protein secondary structure and DNA/RNA detection. The dataset contains cryo-EM maps of protein--nucleic acid complexes at resolutions of 5.0--10.0~\AA{}. To control redundancy, maps were clustered at a global protein sequence identity threshold of 35\%, with no cluster shared between the training and test sets. We retained the original split of 65 training and 18 test entries (Supplementary Table~S3).

\item \textbf{Nucleic acid model building.} Next, we adapted the pretrained model for \emph{de novo} nucleic acid modeling using the \mbox{CryoREAD} benchmark~\cite{wang2023cryoread}. The dataset comprises cryo-EM maps of nucleic acids and protein--nucleic acid complexes at resolutions of 2.0--5.0~\AA{}. Following the original data split, we used 228 entries for training, 58 for validation and 58 for testing (Supplementary Table~S4).

\item \textbf{Protein model building.} We extended our evaluation of \emph{de novo} structure modeling to proteins using the ModelAngelo benchmark~\cite{jamali2024automated}.
The original training set contains 3,715 cryo-EM maps, each paired with a deposited atomic model that provides good coverage of the map.
To reduce computational costs, we randomly selected 1,000 entries from this set, with reported resolutions ranging from 1.27 to 4.0~\AA{}.
We used 800 entries for training and 200 for validation.
The test set consists of the 27 entries used in the original comparison of ModelAngelo with other automated model-building methods (Supplementary Table~S5).

\item \textbf{Protein complex assembly.} Finally, we used the DiffModeler benchmark~\cite{wang2024diffmodeler} to evaluate protein complex assembly.
The dataset contains cryo-EM maps of protein complexes at resolutions of 5.0--10.0~\AA{} and the corresponding deposited structures.
Filtering by map quality, model quality and protein sequence similarity yielded 337 entries, of which 230 were assigned to training, 36 to validation and 71 to testing.
We used the original training and validation sets.
Following the main DiffModeler evaluation protocol, we selected 19 of the 71 test entries for which reliable AlphaFold~2 models were available for all constituent protein chains (Supplementary Table~S6).

\end{itemize}

\subsection*{Self-supervised pretraining of \mname}

We pretrained \mname\ on approximately 22,000 experimental cryo-EM maps using 3D masked autoencoding~\cite{he2022masked} to learn representations of cryo-EM density for downstream structure detection and molecular model building.
For each input volume, we randomly masked a subset of 3D patches and trained the model to reconstruct the masked regions from the surrounding density.
The original density values served as reconstruction targets, allowing \mname\ to learn directly from experimental maps without structural annotations.
We complemented density reconstruction with patch-level contrastive learning to encourage consistency between representations of the same spatial region in masked and complete inputs.

\mname\ used an asymmetric architecture comprising a high-capacity encoder and a lightweight reconstruction head (Extended Data Fig.~\ref{fig:pretrain_architecture}).
The encoder contained 1.8 billion parameters and combined a hierarchical 3D Swin Transformer~\cite{liu2021swin} with a UNETR-style feature recovery pathway~\cite{hatamizadeh2022unetr,tang2022self}.
The Transformer extracted contextual features at multiple spatial scales through shifted-window self-attention.
The feature recovery pathway progressively upsampled and integrated these features through skip connections to restore spatial detail.
The reconstruction head contained 0.2 million parameters and mapped the resulting features to voxel-wise density predictions.
This design concentrated most of the model capacity in the encoder, which we retained and adapted to downstream tasks after pretraining.

Each input was a normalized, single-channel density box $\mathbf{X}$ of $64\times64\times64$ voxels.
A 3D convolution with a $4\times4\times4$ kernel and a stride of 4 projected each non-overlapping patch~\cite{dosovitskiy2020image} into a vector of dimension $D=576$.
After layer normalization, the 4,096 patch tokens formed a $16^3$ grid.

We added a fixed 3D sinusoidal positional encoding~\cite{vaswani2017attention} to each patch embedding.
For a patch at grid coordinates $(x,y,z)$, we concatenated the one-dimensional encodings along the three axes to obtain
\begin{equation}
\label{eq:3d_positional_embedding}
\mathbf{p}_{x,y,z}
=\operatorname{concat}\left(\mathbf{p}_x,\mathbf{p}_y,\mathbf{p}_z\right).
\end{equation}
Each axis contributed $d=D/3=192$ channels.
For each coordinate $u\in\{x,y,z\}$, we defined the $i$th channel as
\begin{equation}
\label{eq:1d_positional_embedding}
\mathbf{p}_u^i =
\begin{cases}
\sin(u\cdot\omega_k), & i=k,\\
\cos(u\cdot\omega_k), & i=k+d/2,
\end{cases}
\qquad
\omega_k=10000^{-2k/d},
\end{equation}
where $k=0,\ldots,d/2-1$ indexes the sinusoidal frequencies.

In each density box, we randomly replaced 75\% of the patch tokens with a learnable mask token~\cite{xie2022simmim}.
The remaining 25\% provided the spatial context for reconstruction.
The Swin Transformer processed the masked grid in four stages.
Between successive stages, patch merging halved the grid size along each axis and doubled the number of channels.
The final stage produced a $2^3$ grid with 4,608 channels.

The feature recovery pathway comprised three upsampling blocks, each of which doubled the grid size along each axis.
At each scale, the block fused the upsampled features with those from the corresponding Transformer stage via a skip connection.
The three blocks restored the $16^3$ patch grid with 576 channels.
A final upsampling block expanded the grid to $64^3$ voxels while retaining all 576 channels.
A multilayer perceptron with six hidden layers and a ReLU output activation predicted the density at each voxel, yielding the reconstructed density box $\widehat{\mathbf{X}}$.

We used two loss terms to guide density reconstruction.
The masked mean squared error (MSE) penalized prediction errors at individual voxels, whereas the 3D structural similarity (SSIM) loss~\cite{wang2004image} compared local density patterns.
We combined these reconstruction losses with a patch-level contrastive loss (InfoNCE)~\cite{oord2018representation} to obtain the pretraining objective
\begin{equation}
\label{eq:pretraining_objective}
L_{\mathrm{pre}}
=\lambda_1L_{\mathrm{MSE}}+\lambda_2L_{\mathrm{SSIM}}+\lambda_3L_{\mathrm{InfoNCE}},
\end{equation}
where $\lambda_1=\lambda_2=\lambda_3=1$ throughout pretraining.

Let $N_{\mathrm{mask}}$ denote the number of voxels in masked patches. We defined the masked MSE as
\begin{equation}
\label{eq:masked_mse_loss}
L_{\mathrm{MSE}}=
\frac{1}{N_{\mathrm{mask}}}\sum_{i=1}^{N_{\mathrm{mask}}}
\left(\widehat{X}_i-X_i\right)^2,
\end{equation}
where $X_i$ is the normalized input density at voxel $i$ and $\widehat{X}_i$ is the corresponding prediction.

For the 3D SSIM loss, we compared $N_{\mathrm{win}}$ pairs of corresponding local windows in the reconstructed and input density boxes.
We defined the loss as one minus the mean SSIM across these pairs,
\begin{equation}
\label{eq:ssim_loss}
L_{\mathrm{SSIM}}=
1-\frac{1}{N_{\mathrm{win}}}\sum_{j=1}^{N_{\mathrm{win}}}
\frac{(2\mu_{\widehat{X},j}\mu_{X,j}+c_1)(2\sigma_{\widehat{X}X,j}+c_2)}
{(\mu_{\widehat{X},j}^{2}+\mu_{X,j}^{2}+c_1)(\sigma_{\widehat{X},j}^{2}+\sigma_{X,j}^{2}+c_2)}.
\end{equation}
For window pair $j$, $\mu_{\widehat{X},j}$ and $\mu_{X,j}$ denote the mean reconstructed and input densities, respectively.
The corresponding variances are $\sigma_{\widehat{X},j}^2$ and $\sigma_{X,j}^2$, and $\sigma_{\widehat{X}X,j}$ denotes the covariance between the two densities.
The constants $c_1$ and $c_2$ ensure numerical stability.

For the InfoNCE loss, we used the same encoder to extract patch embeddings from the masked and complete versions of each density box (Fig.~\ref{fig:main}a).
At each masked position $i$, we paired the embedding inferred from the masked input (the query $\mathbf{q}_i$) with the embedding at the same position in the complete input (the positive key $\mathbf{k}_i^+$).
Embeddings from other positions in the complete input served as negative keys.
After $\ell_2$ normalization, the dot product between each query and key equaled their cosine similarity.
We computed the loss for each query as
\begin{equation}
\label{eq:infonce_single_query}
\ell_i=-
\log\frac{\exp(\mathbf{q}_i\cdot\mathbf{k}_i^+/\tau)}
{\displaystyle\sum_{j=1}^{K}\exp(\mathbf{q}_i\cdot\mathbf{k}_j/\tau)},
\end{equation}
where $K$ is the number of candidate keys, including the positive key, and $\tau$ is the temperature parameter.
Averaging $\ell_i$ over all masked positions yielded the contrastive loss $L_{\mathrm{InfoNCE}}$ in Eq.~\eqref{eq:pretraining_objective}.

We pretrained \mname\ for 100 epochs using AdamW~\cite{loshchilov2017decoupled} with $\beta_1=0.9$, $\beta_2=0.95$ and a weight decay of 0.05.
The learning rate increased linearly to $1\times10^{-3}$ over the first 10 epochs~\cite{goyal2017accurate} and followed a cosine decay schedule~\cite{loshchilov2016sgdr} to $1\times10^{-5}$ over the remaining 90 epochs.
We used a batch size of 4 per GPU and accumulated gradients over 8 steps, yielding an effective batch size of 256.
Pretraining took approximately two months on eight NVIDIA A100 GPUs (80~GB).

\subsection*{Fine-tuning for atom and amino acid detection}

For each detection task, we replaced the reconstruction head of \mname\ with a randomly initialized 3D U-Net decoder~\cite{ronneberger2015u,cciccek20163d} containing 8 million parameters (Extended Data Fig.~\ref{fig:task_decoders}a).
The decoder used upsampling and skip connections to combine features across spatial scales and produce predictions on the original voxel grid.
We jointly optimized the pretrained encoder and the decoder on task-specific labeled data.

Each input was a single-channel cryo-EM density box.
For atom detection, the final classification layer produced seven channels corresponding to background and six atom classes (N, C$\alpha$, C, O, C$\beta$ and other atoms).
For amino acid detection, it produced one channel for each of the 20 standard amino acids.
A sigmoid function applied independently to each channel yielded voxel-wise class probabilities.

We applied deep supervision~\cite{lee2015deeply} at three decoder outputs, giving equal weight to the class-wise Dice loss~\cite{milletari2016v} at each output.
For one class in a density box, we compared the predicted probabilities $P$ with the binary reference labels $Y$ using
\begin{equation}
\label{eq:dice_atom}
L_{\mathrm{Dice}}(P,Y)
=1-\frac{2\sum_{i=1}^{N} p_i y_i+\epsilon}
{\sum_{i=1}^{N} p_i^2+\sum_{i=1}^{N} y_i^2+\epsilon},
\end{equation}
where $N$ is the number of voxels in the box and $p_i$ and $y_i$ denote the predicted probability and reference label at voxel $i$, respectively.
We added a smoothing constant $\epsilon$ to the numerator and denominator for numerical stability.

The loss for each output was the mean Dice loss over the $B$ density boxes and $C$ classes in a mini-batch,
\begin{equation}
\label{eq:batch_dice_atom}
L_{\mathrm{batch}}(P,Y)
=\frac{1}{BC}\sum_{k=1}^{B}\sum_{j=1}^{C}
L_{\mathrm{Dice}}\left(P^{(k,j)},Y^{(k,j)}\right),
\end{equation}
where $P$ and $Y$ denote the predictions and reference labels for the entire mini-batch.
The superscript $(k,j)$ identifies the map for class $j$ in box $k$.

We combined the losses across the $S$ supervised outputs to obtain the training objective
\begin{equation}
\label{eq:deep_supervision}
L_{\mathrm{train}}^{\mathrm{task}}
=\frac{1}{S}\sum_{s=1}^{S}L_{\mathrm{task}}(P^{(s)},Y),
\end{equation}
where $P^{(s)}$ denotes the predictions at output $s$.
For both detection tasks, $L_{\mathrm{task}}=L_{\mathrm{batch}}$ and $S=3$.

The pretrained encoder had a base learning rate of $1\times10^{-4}$, and the decoder had an initial learning rate of $1\times10^{-3}$.
Within the encoder, we applied layer-wise learning rate decay (LLRD)~\cite{he2022masked} to assign lower learning rates to shallower layers.
We divided the layers of the Swin Transformer backbone and the multiscale feature recovery pathway into three groups ordered from shallow to deep.
The learning rate for group $i$ was
\begin{equation}
\label{eq:llrd}
\eta_i=\eta_{\mathrm{enc}}\gamma^{L-i},\qquad i=1,\ldots,L,
\end{equation}
where $\eta_{\mathrm{enc}}$ is the encoder base learning rate, $L=3$ is the number of groups and $\gamma=0.8$ is the decay factor.

We fine-tuned both models for 30 epochs using AdamW with a three-epoch warm-up followed by cosine learning rate decay.
We set the weight decay to 0.01 and clipped the gradient norm to a maximum of 2.

\paragraph{Performance evaluation.}
Performance was assessed through voxel classification for both detection tasks and coordinate localization for C$\alpha$ atoms.

\enlargethispage{11pt}\begingroup\setlength{\baselineskip}{11.25pt}\textbf{Voxel-level evaluation.}
Predictions from individual density boxes were assembled into full-map volumes for evaluation against the corresponding reference label maps. We calculated intersection over union (IoU) and F1 separately for each map, using a probability threshold of 0.5 for both tasks. For atom detection, we computed micro-averaged IoU and F1 by summing the true-positive (TP), false-positive (FP) and false-negative (FN) counts separately across the six foreground classes before calculating the scores. For amino acid detection, we treated all 20 amino acid types as a single foreground class in both the predictions and the reference labels and calculated foreground IoU and F1 from the resulting binary masks. In both cases, IoU and F1 were calculated as
\begin{equation}
\mathrm{IoU}
=
\frac{\mathrm{TP}}{\mathrm{TP}+\mathrm{FP}+\mathrm{FN}},
\qquad
\mathrm{F1}
=
\frac{2\mathrm{TP}}{2\mathrm{TP}+\mathrm{FP}+\mathrm{FN}}.
\label{eq:overall_iou_f1}
\end{equation}
Macro IoU and F1 were calculated by averaging the corresponding class-wise scores over the six atom classes or 20 amino acid classes, excluding background. Background performance was additionally reported among the class-wise results for \mbox{atom detection.}\par\endgroup

\textbf{Coordinate-level C$\alpha$ evaluation.}
To assess localization at the level of individual atoms, discrete C$\alpha$ coordinates were extracted from the predicted C$\alpha$ probability map. Voxels exceeding the probability threshold were spatially clustered, and each cluster was represented by its probability-weighted centroid. Isolated predictions were discarded, and the retained coordinates were converted to physical coordinates using the voxel size and origin recorded in the MRC file. Predicted coordinates were matched to reference C$\alpha$ atoms within a distance threshold of 3~\AA{}. Coordinate-level performance was reported using precision and F1, with recall used to calculate F1:
\begin{equation}
\mathrm{Precision}_{\mathrm{C}\alpha}=\frac{N_{\mathrm{match}}}{N_{\mathrm{pred}}},
\qquad
\mathrm{Recall}_{\mathrm{C}\alpha}=\frac{N_{\mathrm{match}}}{N_{\mathrm{ref}}},
\qquad
\mathrm{F1}_{\mathrm{C}\alpha}=\frac{2\,\mathrm{Precision}_{\mathrm{C}\alpha}\,\mathrm{Recall}_{\mathrm{C}\alpha}}{\mathrm{Precision}_{\mathrm{C}\alpha}+\mathrm{Recall}_{\mathrm{C}\alpha}}.
\label{eq:ca_coordinate_metrics}
\end{equation}
Here, \(N_{\mathrm{match}}\), \(N_{\mathrm{pred}}\) and \(N_{\mathrm{ref}}\) denote the numbers of matched pairs, predicted coordinates and reference C$\alpha$ atoms, respectively.

\subsection*{Fine-tuning for protein secondary structure and DNA/RNA detection}

We fine-tuned a single \mname\ model to predict protein secondary structure and identify DNA/RNA density in cryo-EM maps.
We coupled the pretrained encoder with a randomly initialized 3D U-Net decoder based on the architecture used for atom and amino acid detection.
For each single-channel density box, the final classification layer produced four output channels corresponding to coil, $\beta$-strand, $\alpha$-helix and DNA/RNA~\cite{wang2021detecting}.
Because each valid voxel belonged to a single class, we applied softmax across the four channels to obtain voxel-wise class probabilities.

We jointly optimized the encoder and decoder using class-weighted cross-entropy and Dice losses~\cite{sudre2017generalised}.
To account for differences in class frequency, we assigned a weight $w_c$ to each class $c$ in the cross-entropy term.
We computed this loss over the set $\Omega$ of valid voxels in a density box as
\begin{equation}
\label{eq:ce_ssna}
L_{\mathrm{CE}}(P,Y)
=-\frac{1}{|\Omega|}\sum_{v\in\Omega}\sum_{c=1}^{C}
w_c y_{c,v}\log p_{c,v},
\end{equation}
where $C=4$ is the number of classes and $v$ indexes voxels.
Here, $P=\{p_{c,v}\}$ and $Y=\{y_{c,v}\}$ denote the predicted class probabilities and one-hot reference labels, respectively.

To complement voxel-wise classification with a measure of spatial overlap, we computed the Dice loss for each structural class using Eq.~\eqref{eq:dice_atom} and averaged the four values to obtain $\overline{L}_{\mathrm{Dice}}$.
The combined loss at each supervised decoder output was
\begin{equation}
\label{eq:combined_ssna}
L_{\mathrm{SSNA}}(P,Y)
=L_{\mathrm{CE}}(P,Y)+\lambda\overline{L}_{\mathrm{Dice}}(P,Y),
\end{equation}
with $\lambda=0.7$.
For deep supervision, we averaged this loss across the three decoder outputs using Eq.~\eqref{eq:deep_supervision} with $L_{\mathrm{task}}=L_{\mathrm{SSNA}}$ and $S=3$.

We fine-tuned the model for 30 epochs using AdamW.
The learning rates and other optimization settings were the same as those used for atom and amino acid detection.

\paragraph{Performance evaluation.}

We used STRIDE to assign protein residues to $\alpha$-helices (H, G and I), $\beta$-strands (E, B and b) or coils (all other residues). DNA and RNA nucleotides formed a fourth class.
We evaluated all methods at the same sites on the 2~\AA{} grid where Emap2sec+ made predictions. We calculated each metric separately for each map and averaged the scores across maps for which the metric was defined.

\textbf{Voxel-level evaluation.}
We assigned each voxel the class of the nearest reference heavy atom within 3~\AA{}. We excluded voxels with no heavy atom in this radius and those for which the nearest heavy atoms of two different classes within this radius differed in distance by at most 0.25~\AA{}.
For class $c$, precision and recall were computed as
\begin{equation}
\mathrm{Precision}_{c}
=
\frac{\mathrm{TP}_{c}}
{\mathrm{TP}_{c}+\mathrm{FP}_{c}},
\qquad
\mathrm{Recall}_{c}
=
\frac{\mathrm{TP}_{c}}
{\mathrm{TP}_{c}+\mathrm{FN}_{c}}.
\label{eq:precision_recall_ssna}
\end{equation}
Here, $\mathrm{TP}_{c}$, $\mathrm{FP}_{c}$ and $\mathrm{FN}_{c}$ denote the numbers of true-positive, false-positive and false-negative voxels for class $c$, respectively. The F1 score for each class was calculated from its precision and recall:
\begin{equation}
\mathrm{F1}_{c}
=
\frac{
2\,\mathrm{Precision}_{c}\,\mathrm{Recall}_{c}
}{
\mathrm{Precision}_{c}+\mathrm{Recall}_{c}
}.
\label{eq:f1_ssna}
\end{equation}
Voxel accuracy was the fraction of correctly classified voxels. We calculated overall F1 as the mean of the four class-specific F1 scores weighted by the number of reference voxels in each class.

\textbf{Amino acid and nucleotide evaluation.}
For each amino acid or nucleotide, we counted the predictions at grid points within 3~\AA{} of any of its heavy atoms. Each point contributed one vote per residue. We assigned the class with the most votes, resolving ties in the order coil, $\beta$-strand, $\alpha$-helix and DNA/RNA. Residues with no votes were counted as incorrect. Recall for each class was the fraction of its residues or nucleotides assigned correctly. Q3 was the fraction of correctly classified amino acids. Q4 included both amino acids and nucleotides.

\textbf{Segment-level evaluation.}
We grouped consecutive residues of the same reference class within each protein chain into segments. We considered coils, $\beta$-strands and $\alpha$-helices of at least one, three and six residues, respectively. A segment was correctly detected if at least half of its residues were assigned the correct class. For each class, segment accuracy was calculated as
\begin{equation}
\mathrm{Acc}_{\mathrm{seg}}
=
\frac{M_{\mathrm{correct}}}{M},
\label{eq:segment_acc_ssna}
\end{equation}
where $M$ is the number of reference segments meeting the length criterion and $M_{\mathrm{correct}}$ is the number correctly detected. EMD-3949 had no qualifying $\beta$-strand and was omitted from the mean for this class.

\subsection*{Fine-tuning for nucleic acid model building with CryoREAD}

We adapted \mname\ to replace the initial feature prediction module in CryoREAD.
We coupled the pretrained encoder with a randomly initialized 3D U-Net decoder and jointly fine-tuned both components to predict the structural features required for nucleic acid model building.
The decoder followed the same 8-million-parameter architecture used for atom and amino acid detection, with the final classification layer adapted to produce eight output channels.

For each single-channel cryo-EM density box, the model generated eight probability maps.
Four channels represented protein, phosphate, sugar and base density, and the remaining four predicted base identity (A, C, G and U/T) for sequence assignment.
We applied a sigmoid function independently to each channel to allow multiple structural features to be predicted at the same voxel.
The resulting probability maps were passed to CryoREAD, with the subsequent steps of clustering, backbone graph construction, sequence assignment and full-atom model generation unchanged.

We optimized the model using a combination of focal and Dice losses.
To account for differences in label frequency across channels, we assigned a weight $w_c$ to each channel $c$.
The focal loss further reduced the contribution of confidently classified voxels.
Given the predicted probabilities $P=\{p_{c,v}\}$ and binary reference labels $Y=\{y_{c,v}\}$ over the set $\Omega$ of valid voxels, we computed the focal loss as
\begin{equation}
L_{\mathrm{Focal}}(P,Y)
=
-
\frac{1}{C|\Omega|}
\sum_{c=1}^{C}
\sum_{v\in\Omega}
w_c
(1-p^{t}_{c,v})^{\gamma}
\log p^{t}_{c,v},
\label{eq:focal_cryoread}
\end{equation}
where $C=8$ is the number of output channels and $v$ indexes voxels.
The probability assigned to the reference label is $p^{t}_{c,v}=p_{c,v}$ when $y_{c,v}=1$ and $p^{t}_{c,v}=1-p_{c,v}$ otherwise.
The focusing parameter $\gamma$ controls the extent to which confidently classified voxels are downweighted.

To measure spatial overlap between predicted and reference regions, we computed the Dice loss for each channel using Eq.~\eqref{eq:dice_atom} and averaged the eight values to obtain $\overline{L}_{\mathrm{Dice}}$.
The combined loss at each supervised decoder output was
\begin{equation}
L_{\mathrm{CryoREAD}}(P,Y)
=
\lambda_{\mathrm{Focal}}L_{\mathrm{Focal}}(P,Y)
+
\lambda_{\mathrm{Dice}}\overline{L}_{\mathrm{Dice}}(P,Y),
\label{eq:combined_cryoread}
\end{equation}
with $\lambda_{\mathrm{Focal}}=0.5$ and $\lambda_{\mathrm{Dice}}=1.0$.
For deep supervision, we averaged this loss across the three decoder outputs using Eq.~\eqref{eq:deep_supervision} with $L_{\mathrm{task}}=L_{\mathrm{CryoREAD}}$ and $S=3$.

We fine-tuned the model for 30 epochs using AdamW, with a base learning rate of $3\times10^{-4}$ for the pretrained encoder and an initial learning rate of $2\times10^{-3}$ for the decoder.
The learning rate schedule, layer-wise learning rate decay, weight decay and gradient clipping settings were the same as those used for atom and amino acid detection.

\paragraph{Performance evaluation.}

We used the CryoREAD evaluation procedure to assess base assignment and geometric agreement between the final nucleic acid models and the corresponding reference structures.

\textbf{Sequence precision and recall.}
We calculated sequence precision over predicted nucleotides and sequence recall over reference nucleotides.
A predicted nucleotide $q$ and a reference nucleotide $r$ form a candidate pair if the CryoREAD matching distance satisfies $d(q,r)\leq 5$.
Let $Q_{\mathrm{match}}$ and $R_{\mathrm{match}}$ denote the sets of predicted and reference nucleotides, respectively, with at least one candidate in the other structure.
A nucleotide can have multiple candidates, so these sets can differ in size.

From these candidates, CryoREAD selects a set $M_{\mathrm{seq}}$ of one-to-one pairs with matching bases, treating U and T as equivalent.
The number of pairs, $|M_{\mathrm{seq}}|$, is the numerator for all four scores.
Overall precision uses the set $Q_{\mathrm{valid}}$ of predicted nucleotides with $d(q,r)\leq 10$ for at least one reference nucleotide, whereas overall recall uses the full set of reference nucleotides $R$.
We calculated overall and matched sequence precision as
\begin{equation}
\mathrm{Sequence\ precision}_{\mathrm{overall}}
=
\frac{|M_{\mathrm{seq}}|}{|Q_{\mathrm{valid}}|},
\qquad
\mathrm{Sequence\ precision}_{\mathrm{match}}
=
\frac{|M_{\mathrm{seq}}|}{|Q_{\mathrm{match}}|},
\label{eq:cryoread_sequence_precision}
\end{equation}
and the corresponding sequence recall as
\begin{equation}
\mathrm{Sequence\ recall}_{\mathrm{overall}}
=
\frac{|M_{\mathrm{seq}}|}{|R|},
\qquad
\mathrm{Sequence\ recall}_{\mathrm{match}}
=
\frac{|M_{\mathrm{seq}}|}{|R_{\mathrm{match}}|}.
\label{eq:cryoread_sequence_recall}
\end{equation}

\begin{samepage}
\textbf{RMSD.}
For each reference nucleotide in $R_{\mathrm{match}}$, CryoREAD selects the candidate with the smallest mean distance between corresponding atoms without requiring the bases to match.
The evaluator reports the arithmetic mean of these minimum distances as RMSD,
\begin{equation}
\mathrm{RMSD}_{\mathrm{CryoREAD}}
=
\frac{1}{|R_{\mathrm{match}}|}
\sum_{r\in R_{\mathrm{match}}}
\min_{q:\,d(q,r)\leq 5}
d_{\mathrm{atom}}(q,r),
\label{eq:cryoread_rmsd}
\end{equation}
where $d_{\mathrm{atom}}(q,r)$ denotes the mean distance between corresponding atoms of $q$ and $r$.
\end{samepage}

\subsection*{Fine-tuning for protein model building with ModelAngelo}

We adapted \mname\ to replace the initial C$\alpha$ position predictor in ModelAngelo~\cite{jamali2024automated}.
We coupled the pretrained encoder with a randomly initialized 3D U-Net decoder following the same 8-million-parameter architecture used for atom and amino acid detection.
The final classification layer was adapted to produce a single output channel, and we jointly fine-tuned the encoder and decoder to predict C$\alpha$ positions.

For each single-channel cryo-EM density box, we applied a sigmoid function to the decoder output to obtain a voxel-wise probability map of C$\alpha$ occupancy.
We extracted candidate C$\alpha$ coordinates from this map and used them as initial nodes in the molecular graph.
Graph construction, GNN refinement, sequence assignment and atomic model assembly followed the original ModelAngelo workflow.

As C$\alpha$ positions occupy only a small subset of voxels in a density map, we formulated their prediction as a sparse binary classification task.
We combined focal, Tversky and Dice losses to account for class imbalance and spatial overlap between predicted and reference C$\alpha$ positions.
The focal loss reduced the contribution of easily classified background voxels by modulating the binary cross-entropy loss,
\begin{equation}
L_{\mathrm{Focal}}(P,Y)
=
\frac{1}{C|\Omega|}
\sum_{c=1}^{C}
\sum_{v\in\Omega}
(1-p^{t}_{c,v})^{\gamma}
\ell_{\mathrm{BCE}}(p_{c,v},y_{c,v}),
\label{eq:focal_modelangelo}
\end{equation}
where $C=1$ denotes the single C$\alpha$ output channel and $\Omega$ is the set of valid voxels.
Here, $p_{c,v}$ and $y_{c,v}$ denote the predicted occupancy probability and binary reference label at voxel $v$, respectively, and $\ell_{\mathrm{BCE}}$ denotes binary cross-entropy.
We defined $p^{t}_{c,v}$ as in the preceding section and set the focusing parameter $\gamma=2$ throughout fine-tuning.

We used the Tversky loss~\cite{salehi2017tversky,jamali2022graph} to assign separate weights to false-positive and false-negative predictions in the C$\alpha$ occupancy map.
\begin{equation}
L_{\mathrm{Tversky}}(P,Y)
=
\frac{1}{C}
\sum_{c=1}^{C}
\left(
1-
\frac{\mathrm{TP}_{c}+\epsilon}
{\mathrm{TP}_{c}+\alpha \mathrm{FP}_{c}+\beta \mathrm{FN}_{c}+\epsilon}
\right),
\label{eq:tversky_modelangelo}
\end{equation}
where $\epsilon=1\times10^{-6}$ is a smoothing constant for numerical stability.
We computed the soft counts of true positives, false positives and false negatives from the predicted probabilities and binary reference labels as
\begin{equation}
\mathrm{TP}_{c}
=
\sum_{v\in\Omega} p_{c,v}y_{c,v},
\qquad
\mathrm{FP}_{c}
=
\sum_{v\in\Omega} p_{c,v}(1-y_{c,v}),
\qquad
\mathrm{FN}_{c}
=
\sum_{v\in\Omega} (1-p_{c,v})y_{c,v}.
\label{eq:tversky_terms_modelangelo}
\end{equation}
We set $\alpha=0.3$ and $\beta=0.7$ to penalize missed C$\alpha$ voxels more heavily than spurious predictions.
We also computed the Dice loss using Eq.~\eqref{eq:dice_atom} to measure spatial overlap between the predicted and reference C$\alpha$ occupancy maps.

The combined loss at each supervised decoder output was
\begin{equation}
L_{\mathrm{ModelAngelo}}(P,Y)
=
\lambda_{\mathrm{Focal}}L_{\mathrm{Focal}}(P,Y)
+
\lambda_{\mathrm{Tversky}}L_{\mathrm{Tversky}}(P,Y)
+
\lambda_{\mathrm{Dice}}L_{\mathrm{Dice}}(P,Y).
\label{eq:combined_modelangelo}
\end{equation}
For the first 10 epochs, we optimized the model using focal and Dice losses with weights of 1.0 and 0.5, respectively.
We introduced the Tversky loss with a weight of 1.0 for the remaining 20 epochs while retaining the weights of the other two terms.
For deep supervision, we averaged the combined loss across the three decoder outputs using Eq.~\eqref{eq:deep_supervision} with $L_{\mathrm{task}}=L_{\mathrm{ModelAngelo}}$ and $S=3$.

We fine-tuned the model for 30 epochs using AdamW, with a base learning rate of $2\times10^{-4}$ for the pretrained encoder and an initial learning rate of $2\times10^{-3}$ for the decoder.
The learning rate schedule, layer-wise learning rate decay, weight decay and gradient clipping settings were the same as those used for atom and amino acid detection.

\paragraph{Performance evaluation.}

To assess how the predicted C$\alpha$ positions affected protein model building, we evaluated the final atomic models generated by ModelAngelo on 27 cryo-EM maps from its benchmark test set.
For each map, we matched predicted and reference residues whose C$\alpha$ atoms were within 3~\AA{} of each other.
We evaluated geometric accuracy, residue recovery and sequence assignment using seven metrics.

\textbf{Geometric accuracy.}
We calculated backbone RMSD over matched backbone atoms after least-squares superposition of the predicted and reference structures and C$\alpha$ RMSD over matched C$\alpha$ atoms after structural superposition.
We assessed local structural agreement using the local distance difference test (lDDT)~\cite{mariani2013lddt}, which compares interatomic distances in structurally matched regions.

\textbf{Residue recovery.}
For each map, we expressed the number of matched residue pairs ($\mathrm{TP}$) as a percentage of all reference residues (recall) or all predicted residues (precision).
\begin{gather}
\mathrm{Recall}
=
\frac{\mathrm{TP}}{\mathrm{TP}+\mathrm{FN}},
\label{eq:modelangelo_recall}
\\[4pt]
\mathrm{Precision}
=
\frac{\mathrm{TP}}{\mathrm{TP}+\mathrm{FP}},
\label{eq:modelangelo_precision}
\end{gather}
where $\mathrm{FN}$ and $\mathrm{FP}$ denote the numbers of unmatched reference residues and unmatched predicted residues, respectively.

\textbf{Sequence assignment.}
Sequence match measured the percentage of structurally matched residue pairs with the same amino acid identity.
Sequence coverage extended this assessment to all reference residues, accounting for both residue recovery and the accuracy of amino acid assignment.
For each map, we calculated sequence coverage as
\begin{equation}
\mathrm{Sequence\ coverage}
=
\mathrm{Sequence\ match}
\times
\mathrm{Recall}.
\label{eq:modelangelo_sequence_coverage}
\end{equation}

\subsection*{Fine-tuning for protein complex assembly with DiffModeler}

DiffModeler~\cite{wang2024diffmodeler} predicts backbone density from cryo-EM maps to guide the fitting and assembly of individual protein chains into a complex.
To condition this prediction on features extracted by the pretrained \mname\ encoder, we connected the encoder to a diffusion decoder through a lightweight 3D projection adapter.
The decoder followed the architecture of the original DiffModeler denoising network (Extended Data Fig.~\ref{fig:task_decoders}b), and we initialized its 68 million parameters at random.

We processed cryo-EM density boxes of $64^3$ voxels using the same preprocessing protocol as for pretraining.
For each box, we upsampled the 576-channel encoder features from the $16^3$ patch grid to the original $64^3$ voxel grid.
The projection adapter compressed these features into a four-channel conditioning map.
At each diffusion step, we concatenated this map with the original density box and the current noisy backbone map, each containing a single channel.
The resulting six-channel volume was passed to a 3D U-Net conditioned on the diffusion timestep.
The network incorporated residual blocks and attention at a spatial resolution of $8^3$ voxels and produced a single-channel backbone probability map.
We followed the conditional diffusion formulation of DiffModeler with 100 timesteps.

When we fine-tuned all 1.8 billion parameters of the encoder, the conditioning features became unstable and backbone prediction deteriorated during later epochs.
We therefore adopted a partial fine-tuning strategy.
We froze the patch embedding layer and the shallower Swin Transformer stages, while allowing the deepest Swin Transformer stage and the multiscale feature recovery blocks to adapt to the downstream task.
We jointly optimized these components with all parameters of the projection adapter and diffusion decoder.

Following the original DiffModeler implementation, we used the Dice loss to measure spatial overlap between the predicted backbone probability map $P$ and the corresponding binary reference map $Y$.
For each density box, we computed the loss as
\begin{equation}
L_{\mathrm{DiffModeler}}(P,Y)
=
1-
\frac{
2\sum_{i=1}^{N} p_i y_i+\epsilon
}{
\sum_{i=1}^{N} p_i+\sum_{i=1}^{N} y_i+\epsilon
},
\label{eq:diffmodeler_dice}
\end{equation}
where $N$ is the number of voxels in the density box, and $p_i$ and $y_i$ denote the predicted backbone probability and binary reference label at voxel $i$, respectively.
We set the smoothing constant $\epsilon=1\times10^{-6}$ for numerical stability.

We fine-tuned the model for 20 epochs using Adam with a weight decay of 0.01.
The trainable encoder layers had a base learning rate of $1\times10^{-6}$, with a layer-wise learning rate decay factor of 0.8.
We used a learning rate of $1\times10^{-4}$ for both the projection adapter and the diffusion decoder.

During inference, we combined predictions from individual density boxes into a backbone probability map covering the full cryo-EM volume.
In overlapping regions, we retained the highest predicted probability at each voxel.
We passed the resulting map to the original DiffModeler workflow for local dense point (LDP) extraction~\cite{terashi2018novo}, protein chain fitting with VESPER~\cite{han2021vesper} and complex assembly.

\paragraph{Performance evaluation.}

We evaluated the assembled protein complexes on 19 cryo-EM maps from the DiffModeler benchmark for which reliable AlphaFold~2 models were available for all constituent chains.
We aligned each predicted complex to its reference structure using MM-align~\cite{mukherjee2009mm} and evaluated structural agreement, alignment coverage and sequence identity using five metrics.

\textbf{RMSD.}
We assessed geometric agreement within the aligned regions by calculating the root mean square deviation (RMSD) over the $K$ residue pairs aligned by MM-align,
\begin{equation}
\mathrm{RMSD}
=
\sqrt{
\frac{1}{K}
\sum_{i=1}^{K}
d_i^2
},
\label{eq:diffmodeler_rmsd}
\end{equation}
where $d_i$ is the distance between the residues in aligned pair $i$ after structural superposition.

\textbf{TM-score.}
To assess global structural similarity between the predicted and reference complexes, we used the TM-score~\cite{zhang2005tm} normalized by the number of residues $N$ in the reference structure,
\begin{equation}
\mathrm{TM\text{-}score}
=
\frac{1}{N}
\sum_{i=1}^{K}
\frac{1}
{1+\left(d_i/d_0(N)\right)^2},
\label{eq:diffmodeler_tm_score}
\end{equation}
where $d_i$ is the distance between the residues in aligned pair $i$ after superposition for TM-score calculation.
The length-dependent normalization factor $d_0(N)=1.24\sqrt[3]{N-15}-1.8$ followed the MM-align implementation.
Higher TM-scores indicate closer agreement in the overall arrangement of protein chains.

\textbf{Alignment ratio and sequence identity.}
For each complex, we calculated the alignment ratio as the proportion of reference residues covered by the structural alignment.
We assessed sequence identity among aligned residue pairs (SeqID) and across all reference residues (overall SeqID).
Let $N$ denote the total number of reference residues, $K$ the number of aligned residue pairs and $L$ the number of aligned pairs with identical amino acids.
We calculated the three metrics as
\begin{gather}
\mathrm{SeqID}
=
\frac{L}{K},
\label{eq:diffmodeler_seqid_align}\\
\mathrm{Alignment\ ratio}
=
\frac{K}{N},
\label{eq:diffmodeler_align_ratio}\\
\mathrm{Overall\ SeqID}
=
\frac{L}{N}.
\label{eq:diffmodeler_seqid}
\end{gather}

\section*{Data availability}

The cryo-EM density maps and reference atomic structures used in this study are publicly available from the Electron Microscopy Data Bank (EMDB, \url{https://www.ebi.ac.uk/emdb/}) and the Protein Data Bank (PDB, \url{https://www.rcsb.org/}), respectively.
The datasets for self-supervised pretraining and validation are listed in Supplementary Table~S1.
The datasets for the five downstream tasks are provided in Supplementary Tables~S2--S6.

\section*{Code availability}

The source code for the \mname\ model architecture, cryo-EM map preprocessing and inference is publicly available on GitHub (\url{https://github.com/Jeffiryyyy/Cryomni}).

\begingroup
\let\savedthebibliography\thebibliography
\renewcommand{\thebibliography}[1]{%
  \savedthebibliography{#1}%
  \setlength{\itemsep}{0pt minus 0.75pt}%
}
\bibliography{reference}

\begin{thebibliography}{10}
\urlstyle{rm}
\expandafter\ifx\csname url\endcsname\relax
  \def\url#1{\texttt{#1}}\fi
\expandafter\ifx\csname urlprefix\endcsname\relax\def\urlprefix{URL }\fi
\expandafter\ifx\csname doiprefix\endcsname\relax\def\doiprefix{DOI: }\fi
\providecommand{\bibinfo}[2]{#2}
\providecommand{\eprint}[2][]{\url{#2}}

\bibitem{laskowski2008understanding}
\bibinfo{author}{Laskowski, R.~A.} \& \bibinfo{author}{Thornton, J.~M.}
\newblock \bibinfo{journal}{\bibinfo{title}{Understanding the molecular
  machinery of genetics through {3D} structures}}.
\newblock {\emph{\JournalTitle{Nature Reviews Genetics}}}
  \textbf{\bibinfo{volume}{9}}, \bibinfo{pages}{141--151}
  (\bibinfo{year}{2008}).

\bibitem{vallat2024structural}
\bibinfo{author}{Vallat, B.} \& \bibinfo{author}{Berman, H.~M.}
\newblock \bibinfo{journal}{\bibinfo{title}{Structural highlights of
  macromolecular complexes and assemblies}}.
\newblock {\emph{\JournalTitle{Current Opinion in Structural Biology}}}
  \textbf{\bibinfo{volume}{85}}, \bibinfo{pages}{102773}
  (\bibinfo{year}{2024}).

\bibitem{cebi2024cryoem}
\bibinfo{author}{Cebi, E.}, \bibinfo{author}{Lee, J.},
  \bibinfo{author}{Subramani, V.~K.} \emph{et~al.}
\newblock \bibinfo{journal}{\bibinfo{title}{Cryo-electron microscopy-based drug
  design}}.
\newblock {\emph{\JournalTitle{Frontiers in Molecular Biosciences}}}
  \textbf{\bibinfo{volume}{11}}, \bibinfo{pages}{1342179}
  (\bibinfo{year}{2024}).

\bibitem{li2013electron}
\bibinfo{author}{Li, X.} \emph{et~al.}
\newblock \bibinfo{journal}{\bibinfo{title}{Electron counting and beam-induced
  motion correction enable near-atomic-resolution single-particle {cryo-EM}}}.
\newblock {\emph{\JournalTitle{Nature Methods}}} \textbf{\bibinfo{volume}{10}},
  \bibinfo{pages}{584--590} (\bibinfo{year}{2013}).

\bibitem{passmore2016specimen}
\bibinfo{author}{Passmore, L.~A.} \& \bibinfo{author}{Russo, C.~J.}
\newblock \bibinfo{journal}{\bibinfo{title}{Specimen preparation for
  high-resolution {cryo-EM}}}.
\newblock {\emph{\JournalTitle{Methods in Enzymology}}}
  \textbf{\bibinfo{volume}{579}}, \bibinfo{pages}{51--86}
  (\bibinfo{year}{2016}).

\bibitem{scheres2012relion}
\bibinfo{author}{Scheres, S.~H.}
\newblock \bibinfo{journal}{\bibinfo{title}{{RELION}: implementation of a
  {Bayesian} approach to {cryo-EM} structure determination}}.
\newblock {\emph{\JournalTitle{Journal of Structural Biology}}}
  \textbf{\bibinfo{volume}{180}}, \bibinfo{pages}{519--530}
  (\bibinfo{year}{2012}).

\bibitem{punjani2017cryosparc}
\bibinfo{author}{Punjani, A.}, \bibinfo{author}{Rubinstein, J.~L.},
  \bibinfo{author}{Fleet, D.~J.} \& \bibinfo{author}{Brubaker, M.~A.}
\newblock \bibinfo{journal}{\bibinfo{title}{{cryoSPARC}: algorithms for rapid
  unsupervised {cryo-EM} structure determination}}.
\newblock {\emph{\JournalTitle{Nature Methods}}} \textbf{\bibinfo{volume}{14}},
  \bibinfo{pages}{290--296} (\bibinfo{year}{2017}).

\bibitem{zivanov2018new}
\bibinfo{author}{Zivanov, J.} \emph{et~al.}
\newblock \bibinfo{journal}{\bibinfo{title}{New tools for automated
  high-resolution {cryo-EM} structure determination in {RELION-3}}}.
\newblock {\emph{\JournalTitle{eLife}}} \textbf{\bibinfo{volume}{7}},
  \bibinfo{pages}{e42166} (\bibinfo{year}{2018}).

\bibitem{kuhlbrandt2014resolution}
\bibinfo{author}{K{\"u}hlbrandt, W.}
\newblock \bibinfo{journal}{\bibinfo{title}{The resolution revolution}}.
\newblock {\emph{\JournalTitle{Science}}} \textbf{\bibinfo{volume}{343}},
  \bibinfo{pages}{1443--1444} (\bibinfo{year}{2014}).

\bibitem{nakane2020single}
\bibinfo{author}{Nakane, T.} \emph{et~al.}
\newblock \bibinfo{journal}{\bibinfo{title}{Single-particle cryo-{EM} at atomic
  resolution}}.
\newblock {\emph{\JournalTitle{Nature}}} \textbf{\bibinfo{volume}{587}},
  \bibinfo{pages}{152--156} (\bibinfo{year}{2020}).

\bibitem{yip2020atomic}
\bibinfo{author}{Yip, K.~M.}, \bibinfo{author}{Fischer, N.},
  \bibinfo{author}{Paknia, E.}, \bibinfo{author}{Chari, A.} \&
  \bibinfo{author}{Stark, H.}
\newblock \bibinfo{journal}{\bibinfo{title}{Atomic-resolution protein structure
  determination by cryo-{EM}}}.
\newblock {\emph{\JournalTitle{Nature}}} \textbf{\bibinfo{volume}{587}},
  \bibinfo{pages}{157--161} (\bibinfo{year}{2020}).

\bibitem{wwpdb2024emdb}
\bibinfo{author}{{wwPDB Consortium}}.
\newblock \bibinfo{journal}{\bibinfo{title}{{EMDB}---the {Electron Microscopy
  Data Bank}}}.
\newblock {\emph{\JournalTitle{Nucleic Acids Research}}}
  \textbf{\bibinfo{volume}{52}}, \bibinfo{pages}{D456--D465}
  (\bibinfo{year}{2024}).

\bibitem{punjani20233dflex}
\bibinfo{author}{Punjani, A.} \& \bibinfo{author}{Fleet, D.~J.}
\newblock \bibinfo{journal}{\bibinfo{title}{{3DFlex}: determining structure and
  motion of flexible proteins from {cryo-EM}}}.
\newblock {\emph{\JournalTitle{Nature Methods}}} \textbf{\bibinfo{volume}{20}},
  \bibinfo{pages}{860--870} (\bibinfo{year}{2023}).

\bibitem{sanchez2021deepemhancer}
\bibinfo{author}{Sanchez-Garcia, R.} \emph{et~al.}
\newblock \bibinfo{journal}{\bibinfo{title}{{DeepEMhancer}: a deep learning
  solution for {cryo-EM} volume post-processing}}.
\newblock {\emph{\JournalTitle{Communications Biology}}}
  \textbf{\bibinfo{volume}{4}}, \bibinfo{pages}{874} (\bibinfo{year}{2021}).

\bibitem{he2023improvement}
\bibinfo{author}{He, J.}, \bibinfo{author}{Li, T.} \& \bibinfo{author}{Huang,
  S.-Y.}
\newblock \bibinfo{journal}{\bibinfo{title}{Improvement of {cryo-EM} maps by
  simultaneous local and non-local deep learning}}.
\newblock {\emph{\JournalTitle{Nature Communications}}}
  \textbf{\bibinfo{volume}{14}}, \bibinfo{pages}{3217} (\bibinfo{year}{2023}).

\bibitem{wang2021detecting}
\bibinfo{author}{Wang, X.} \emph{et~al.}
\newblock \bibinfo{journal}{\bibinfo{title}{Detecting protein and {DNA/RNA}
  structures in {cryo-EM} maps of intermediate resolution using deep
  learning}}.
\newblock {\emph{\JournalTitle{Nature Communications}}}
  \textbf{\bibinfo{volume}{12}}, \bibinfo{pages}{2302} (\bibinfo{year}{2021}).

\bibitem{pfab2021deeptracer}
\bibinfo{author}{Pfab, J.}, \bibinfo{author}{Phan, N.~M.} \&
  \bibinfo{author}{Si, D.}
\newblock \bibinfo{journal}{\bibinfo{title}{{DeepTracer} for fast de novo
  {cryo-EM} protein structure modeling and special studies on {CoV}-related
  complexes}}.
\newblock {\emph{\JournalTitle{Proceedings of the National Academy of
  Sciences}}} \textbf{\bibinfo{volume}{118}}, \bibinfo{pages}{e2017525118}
  (\bibinfo{year}{2021}).

\bibitem{terashi2024deepmainmast}
\bibinfo{author}{Terashi, G.}, \bibinfo{author}{Wang, X.},
  \bibinfo{author}{Prasad, D.}, \bibinfo{author}{Nakamura, T.} \&
  \bibinfo{author}{Kihara, D.}
\newblock \bibinfo{journal}{\bibinfo{title}{{DeepMainmast}: integrated protocol
  of protein structure modeling for {cryo-EM} with deep learning and structure
  prediction}}.
\newblock {\emph{\JournalTitle{Nature Methods}}} \textbf{\bibinfo{volume}{21}},
  \bibinfo{pages}{122--131} (\bibinfo{year}{2024}).

\bibitem{jamali2024automated}
\bibinfo{author}{Jamali, K.} \emph{et~al.}
\newblock \bibinfo{journal}{\bibinfo{title}{Automated model building and
  protein identification in {cryo-EM} maps}}.
\newblock {\emph{\JournalTitle{Nature}}} \textbf{\bibinfo{volume}{628}},
  \bibinfo{pages}{450--457} (\bibinfo{year}{2024}).

\bibitem{wang2023cryoread}
\bibinfo{author}{Wang, X.}, \bibinfo{author}{Terashi, G.} \&
  \bibinfo{author}{Kihara, D.}
\newblock \bibinfo{journal}{\bibinfo{title}{{CryoREAD}: de novo structure
  modeling for nucleic acids in {cryo-EM} maps using deep learning}}.
\newblock {\emph{\JournalTitle{Nature Methods}}} \textbf{\bibinfo{volume}{20}},
  \bibinfo{pages}{1739--1747} (\bibinfo{year}{2023}).

\bibitem{wang2024diffmodeler}
\bibinfo{author}{Wang, X.}, \bibinfo{author}{Zhu, H.},
  \bibinfo{author}{Terashi, G.}, \bibinfo{author}{Taluja, M.} \&
  \bibinfo{author}{Kihara, D.}
\newblock \bibinfo{journal}{\bibinfo{title}{{DiffModeler}: large macromolecular
  structure modeling for cryo-{EM} maps using a diffusion model}}.
\newblock {\emph{\JournalTitle{Nature Methods}}} \textbf{\bibinfo{volume}{21}},
  \bibinfo{pages}{2307--2317} (\bibinfo{year}{2024}).

\bibitem{terashi2022residue}
\bibinfo{author}{Terashi, G.}, \bibinfo{author}{Wang, X.},
  \bibinfo{author}{Maddhuri Venkata~Subramaniya, S.~R.},
  \bibinfo{author}{Tesmer, J.~J.} \& \bibinfo{author}{Kihara, D.}
\newblock \bibinfo{journal}{\bibinfo{title}{Residue-wise local quality
  estimation for protein models from {cryo-EM} maps}}.
\newblock {\emph{\JournalTitle{Nature Methods}}} \textbf{\bibinfo{volume}{19}},
  \bibinfo{pages}{1116--1125} (\bibinfo{year}{2022}).

\bibitem{giri2024cryo2structdata}
\bibinfo{author}{Giri, N.}, \bibinfo{author}{Wang, L.} \&
  \bibinfo{author}{Cheng, J.}
\newblock \bibinfo{journal}{\bibinfo{title}{{Cryo2StructData}: A large labeled
  {cryo-EM} density map dataset for {AI}-based modeling of protein
  structures}}.
\newblock {\emph{\JournalTitle{Scientific Data}}}
  \textbf{\bibinfo{volume}{11}}, \bibinfo{pages}{458} (\bibinfo{year}{2024}).

\bibitem{devlin2019bert}
\bibinfo{author}{Devlin, J.}, \bibinfo{author}{Chang, M.-W.},
  \bibinfo{author}{Lee, K.} \& \bibinfo{author}{Toutanova, K.}
\newblock \bibinfo{title}{{BERT}: Pre-training of deep bidirectional
  transformers for language understanding}.
\newblock In \emph{\bibinfo{booktitle}{Proceedings of the 2019 Conference of
  the North American Chapter of the Association for Computational Linguistics:
  Human Language Technologies, Volume 1 (Long and Short Papers)}},
  \bibinfo{pages}{4171--4186} (\bibinfo{year}{2019}).

\bibitem{brown2020language}
\bibinfo{author}{Brown, T.} \emph{et~al.}
\newblock \bibinfo{journal}{\bibinfo{title}{Language models are few-shot
  learners}}.
\newblock {\emph{\JournalTitle{Advances in Neural Information Processing
  Systems}}} \textbf{\bibinfo{volume}{33}}, \bibinfo{pages}{1877--1901}
  (\bibinfo{year}{2020}).

\bibitem{bommasani2021opportunities}
\bibinfo{author}{Bommasani, R.} \emph{et~al.}
\newblock \bibinfo{journal}{\bibinfo{title}{On the opportunities and risks of
  foundation models}}.
\newblock {\emph{\JournalTitle{arXiv preprint arXiv:2108.07258}}}
  (\bibinfo{year}{2021}).

\bibitem{dosovitskiy2020image}
\bibinfo{author}{Dosovitskiy, A.} \emph{et~al.}
\newblock \bibinfo{journal}{\bibinfo{title}{An image is worth 16x16 words:
  Transformers for image recognition at scale}}.
\newblock {\emph{\JournalTitle{arXiv preprint arXiv:2010.11929}}}
  (\bibinfo{year}{2020}).

\bibitem{he2022masked}
\bibinfo{author}{He, K.} \emph{et~al.}
\newblock \bibinfo{title}{Masked autoencoders are scalable vision learners}.
\newblock In \emph{\bibinfo{booktitle}{Proceedings of the IEEE/CVF Conference
  on Computer Vision and Pattern Recognition}}, \bibinfo{pages}{16000--16009}
  (\bibinfo{year}{2022}).

\bibitem{rives2021biological}
\bibinfo{author}{Rives, A.} \emph{et~al.}
\newblock \bibinfo{journal}{\bibinfo{title}{Biological structure and function
  emerge from scaling unsupervised learning to 250 million protein sequences}}.
\newblock {\emph{\JournalTitle{Proceedings of the National Academy of
  Sciences}}} \textbf{\bibinfo{volume}{118}}, \bibinfo{pages}{e2016239118}
  (\bibinfo{year}{2021}).

\bibitem{lin2023evolutionary}
\bibinfo{author}{Lin, Z.} \emph{et~al.}
\newblock \bibinfo{journal}{\bibinfo{title}{Evolutionary-scale prediction of
  atomic-level protein structure with a language model}}.
\newblock {\emph{\JournalTitle{Science}}} \textbf{\bibinfo{volume}{379}},
  \bibinfo{pages}{1123--1130} (\bibinfo{year}{2023}).

\bibitem{zhou2024cryofm}
\bibinfo{author}{Zhou, Y.}, \bibinfo{author}{Li, Y.}, \bibinfo{author}{Yuan,
  J.} \& \bibinfo{author}{Gu, Q.}
\newblock \bibinfo{journal}{\bibinfo{title}{{CryoFM}: A flow-based foundation
  model for {cryo-EM} densities}}.
\newblock {\emph{\JournalTitle{arXiv preprint arXiv:2410.08631}}}
  (\bibinfo{year}{2024}).

\bibitem{fu2026cryolvm}
\bibinfo{author}{Fu, W.}, \bibinfo{author}{Shu, K.}, \bibinfo{author}{Xu, K.}
  \& \bibinfo{author}{Zhang, Q.~C.}
\newblock \bibinfo{title}{{CryoLVM}: Self-supervised learning from {cryo-EM}
  density maps with large vision models}.
\newblock In \emph{\bibinfo{booktitle}{International Conference on Learning
  Representations}} (\bibinfo{year}{2026}).

\bibitem{tang2022self}
\bibinfo{author}{Tang, Y.} \emph{et~al.}
\newblock \bibinfo{title}{Self-supervised pre-training of {Swin Transformers}
  for {3D} medical image analysis}.
\newblock In \emph{\bibinfo{booktitle}{Proceedings of the IEEE/CVF Conference
  on Computer Vision and Pattern Recognition}}, \bibinfo{pages}{20730--20740}
  (\bibinfo{year}{2022}).

\bibitem{oord2018representation}
\bibinfo{author}{Oord, A. v.~d.}, \bibinfo{author}{Li, Y.} \&
  \bibinfo{author}{Vinyals, O.}
\newblock \bibinfo{journal}{\bibinfo{title}{Representation learning with
  contrastive predictive coding}}.
\newblock {\emph{\JournalTitle{arXiv preprint arXiv:1807.03748}}}
  (\bibinfo{year}{2018}).

\bibitem{wang2004image}
\bibinfo{author}{Wang, Z.}, \bibinfo{author}{Bovik, A.~C.},
  \bibinfo{author}{Sheikh, H.~R.} \& \bibinfo{author}{Simoncelli, E.~P.}
\newblock \bibinfo{journal}{\bibinfo{title}{Image quality assessment: from
  error visibility to structural similarity}}.
\newblock {\emph{\JournalTitle{IEEE Transactions on Image Processing}}}
  \textbf{\bibinfo{volume}{13}}, \bibinfo{pages}{600--612}
  (\bibinfo{year}{2004}).

\bibitem{su2026cryoatom}
\bibinfo{author}{Su, B.}, \bibinfo{author}{Huang, K.}, \bibinfo{author}{Peng,
  Z.}, \bibinfo{author}{Amunts, A.} \& \bibinfo{author}{Yang, J.}
\newblock \bibinfo{journal}{\bibinfo{title}{{CryoAtom} improves model building
  for {cryo-EM}}}.
\newblock {\emph{\JournalTitle{Nature Structural \& Molecular Biology}}}
  \textbf{\bibinfo{volume}{33}}, \bibinfo{pages}{351--361}
  (\bibinfo{year}{2026}).

\bibitem{du2015glycine}
\bibinfo{author}{Du, J.}, \bibinfo{author}{L{\"u}, W.}, \bibinfo{author}{Wu,
  S.}, \bibinfo{author}{Cheng, Y.} \& \bibinfo{author}{Gouaux, E.}
\newblock \bibinfo{journal}{\bibinfo{title}{Glycine receptor mechanism
  elucidated by electron cryo-microscopy}}.
\newblock {\emph{\JournalTitle{Nature}}} \textbf{\bibinfo{volume}{526}},
  \bibinfo{pages}{224--229} (\bibinfo{year}{2015}).

\bibitem{zeytuni2017near}
\bibinfo{author}{Zeytuni, N.} \emph{et~al.}
\newblock \bibinfo{journal}{\bibinfo{title}{Near-atomic resolution cryoelectron
  microscopy structure of the 30-fold homooligomeric {SpoIIIAG} channel
  essential to spore formation in {Bacillus subtilis}}}.
\newblock {\emph{\JournalTitle{Proceedings of the National Academy of
  Sciences}}} \textbf{\bibinfo{volume}{114}}, \bibinfo{pages}{E7073--E7081}
  (\bibinfo{year}{2017}).

\bibitem{li2024automated}
\bibinfo{author}{Li, T.}, \bibinfo{author}{Cao, H.}, \bibinfo{author}{He, J.}
  \& \bibinfo{author}{Huang, S.-Y.}
\newblock \bibinfo{journal}{\bibinfo{title}{Automated detection and de novo
  structure modeling of nucleic acids from {cryo-EM} maps}}.
\newblock {\emph{\JournalTitle{Nature Communications}}}
  \textbf{\bibinfo{volume}{15}}, \bibinfo{pages}{9367} (\bibinfo{year}{2024}).

\bibitem{bertram2017cryo}
\bibinfo{author}{Bertram, K.} \emph{et~al.}
\newblock \bibinfo{journal}{\bibinfo{title}{{Cryo-EM} structure of a human
  spliceosome activated for step 2 of splicing}}.
\newblock {\emph{\JournalTitle{Nature}}} \textbf{\bibinfo{volume}{542}},
  \bibinfo{pages}{318--323} (\bibinfo{year}{2017}).

\bibitem{wilkinson2019structure}
\bibinfo{author}{Wilkinson, M.} \emph{et~al.}
\newblock \bibinfo{journal}{\bibinfo{title}{Structure of the {DNA}-bound spacer
  capture complex of a type {II} {CRISPR-Cas} system}}.
\newblock {\emph{\JournalTitle{Molecular Cell}}} \textbf{\bibinfo{volume}{75}},
  \bibinfo{pages}{90--101.e5} (\bibinfo{year}{2019}).

\bibitem{liu2019structures}
\bibinfo{author}{Liu, C.}, \bibinfo{author}{Yang, Y.} \&
  \bibinfo{author}{Schatz, D.~G.}
\newblock \bibinfo{journal}{\bibinfo{title}{Structures of a {RAG}-like
  transposase during cut-and-paste transposition}}.
\newblock {\emph{\JournalTitle{Nature}}} \textbf{\bibinfo{volume}{575}},
  \bibinfo{pages}{540--544} (\bibinfo{year}{2019}).

\bibitem{nguyen2016cryo}
\bibinfo{author}{Nguyen, T. H.~D.} \emph{et~al.}
\newblock \bibinfo{journal}{\bibinfo{title}{{Cryo-EM} structure of the yeast
  {U4/U6.U5} {tri-snRNP} at {3.7~\AA{}} resolution}}.
\newblock {\emph{\JournalTitle{Nature}}} \textbf{\bibinfo{volume}{530}},
  \bibinfo{pages}{298--302} (\bibinfo{year}{2016}).

\bibitem{scarselli2008graph}
\bibinfo{author}{Scarselli, F.}, \bibinfo{author}{Gori, M.},
  \bibinfo{author}{Tsoi, A.~C.}, \bibinfo{author}{Hagenbuchner, M.} \&
  \bibinfo{author}{Monfardini, G.}
\newblock \bibinfo{journal}{\bibinfo{title}{The graph neural network model}}.
\newblock {\emph{\JournalTitle{IEEE Transactions on Neural Networks}}}
  \textbf{\bibinfo{volume}{20}}, \bibinfo{pages}{61--80}
  (\bibinfo{year}{2008}).

\bibitem{mistry2013challenges}
\bibinfo{author}{Mistry, J.}, \bibinfo{author}{Finn, R.~D.},
  \bibinfo{author}{Eddy, S.~R.}, \bibinfo{author}{Bateman, A.} \&
  \bibinfo{author}{Punta, M.}
\newblock \bibinfo{journal}{\bibinfo{title}{Challenges in homology search:
  {HMMER3} and convergent evolution of coiled-coil regions}}.
\newblock {\emph{\JournalTitle{Nucleic Acids Research}}}
  \textbf{\bibinfo{volume}{41}}, \bibinfo{pages}{e121--e121}
  (\bibinfo{year}{2013}).

\bibitem{krogh1994hidden}
\bibinfo{author}{Krogh, A.}, \bibinfo{author}{Brown, M.},
  \bibinfo{author}{Mian, I.~S.}, \bibinfo{author}{Sj{\"o}lander, K.} \&
  \bibinfo{author}{Haussler, D.}
\newblock \bibinfo{journal}{\bibinfo{title}{Hidden {Markov} models in
  computational biology: Applications to protein modeling}}.
\newblock {\emph{\JournalTitle{Journal of Molecular Biology}}}
  \textbf{\bibinfo{volume}{235}}, \bibinfo{pages}{1501--1531}
  (\bibinfo{year}{1994}).

\bibitem{eddy2011accelerated}
\bibinfo{author}{Eddy, S.~R.}
\newblock \bibinfo{journal}{\bibinfo{title}{Accelerated profile {HMM}
  searches}}.
\newblock {\emph{\JournalTitle{PLoS Computational Biology}}}
  \textbf{\bibinfo{volume}{7}}, \bibinfo{pages}{e1002195}
  (\bibinfo{year}{2011}).

\bibitem{gahura2022ancestral}
\bibinfo{author}{Gahura, O.} \emph{et~al.}
\newblock \bibinfo{journal}{\bibinfo{title}{An ancestral interaction module
  promotes oligomerization in divergent mitochondrial {ATP} synthases}}.
\newblock {\emph{\JournalTitle{Nature Communications}}}
  \textbf{\bibinfo{volume}{13}}, \bibinfo{pages}{5989} (\bibinfo{year}{2022}).

\bibitem{zhan2023nodavirus}
\bibinfo{author}{Zhan, H.} \emph{et~al.}
\newblock \bibinfo{journal}{\bibinfo{title}{Nodavirus {RNA} replication crown
  architecture reveals proto-crown precursor and viral protein {A}
  conformational switching}}.
\newblock {\emph{\JournalTitle{Proceedings of the National Academy of
  Sciences}}} \textbf{\bibinfo{volume}{120}}, \bibinfo{pages}{e2217412120}
  (\bibinfo{year}{2023}).

\bibitem{jumper2021highly}
\bibinfo{author}{Jumper, J.} \emph{et~al.}
\newblock \bibinfo{journal}{\bibinfo{title}{Highly accurate protein structure
  prediction with {AlphaFold}}}.
\newblock {\emph{\JournalTitle{Nature}}} \textbf{\bibinfo{volume}{596}},
  \bibinfo{pages}{583--589} (\bibinfo{year}{2021}).

\bibitem{schraidt2011three}
\bibinfo{author}{Schraidt, O.} \& \bibinfo{author}{Marlovits, T.~C.}
\newblock \bibinfo{journal}{\bibinfo{title}{Three-dimensional model of
  {Salmonella}'s needle complex at subnanometer resolution}}.
\newblock {\emph{\JournalTitle{Science}}} \textbf{\bibinfo{volume}{331}},
  \bibinfo{pages}{1192--1195} (\bibinfo{year}{2011}).

\bibitem{majumder2019cryo}
\bibinfo{author}{Majumder, P.} \emph{et~al.}
\newblock \bibinfo{journal}{\bibinfo{title}{{Cryo-EM} structures of the
  archaeal {PAN}-proteasome reveal an around-the-ring {ATPase} cycle}}.
\newblock {\emph{\JournalTitle{Proceedings of the National Academy of
  Sciences}}} \textbf{\bibinfo{volume}{116}}, \bibinfo{pages}{534--539}
  (\bibinfo{year}{2019}).

\bibitem{liu2021swin}
\bibinfo{author}{Liu, Z.} \emph{et~al.}
\newblock \bibinfo{title}{{Swin Transformer}: Hierarchical vision transformer
  using shifted windows}.
\newblock In \emph{\bibinfo{booktitle}{Proceedings of the IEEE/CVF
  International Conference on Computer Vision}}, \bibinfo{pages}{10012--10022}
  (\bibinfo{year}{2021}).

\bibitem{hatamizadeh2022unetr}
\bibinfo{author}{Hatamizadeh, A.} \emph{et~al.}
\newblock \bibinfo{title}{{UNETR}: Transformers for {3D} medical image
  segmentation}.
\newblock In \emph{\bibinfo{booktitle}{Proceedings of the IEEE/CVF Winter
  Conference on Applications of Computer Vision}}, \bibinfo{pages}{574--584}
  (\bibinfo{year}{2022}).

\bibitem{vaswani2017attention}
\bibinfo{author}{Vaswani, A.} \emph{et~al.}
\newblock \bibinfo{journal}{\bibinfo{title}{Attention is all you need}}.
\newblock {\emph{\JournalTitle{Advances in Neural Information Processing
  Systems}}} \textbf{\bibinfo{volume}{30}} (\bibinfo{year}{2017}).

\bibitem{xie2022simmim}
\bibinfo{author}{Xie, Z.} \emph{et~al.}
\newblock \bibinfo{title}{{SimMIM}: A simple framework for masked image
  modeling}.
\newblock In \emph{\bibinfo{booktitle}{Proceedings of the IEEE/CVF Conference
  on Computer Vision and Pattern Recognition}}, \bibinfo{pages}{9653--9663}
  (\bibinfo{year}{2022}).

\bibitem{loshchilov2017decoupled}
\bibinfo{author}{Loshchilov, I.} \& \bibinfo{author}{Hutter, F.}
\newblock \bibinfo{journal}{\bibinfo{title}{Decoupled weight decay
  regularization}}.
\newblock {\emph{\JournalTitle{arXiv preprint arXiv:1711.05101}}}
  (\bibinfo{year}{2017}).

\bibitem{goyal2017accurate}
\bibinfo{author}{Goyal, P.} \emph{et~al.}
\newblock \bibinfo{journal}{\bibinfo{title}{Accurate, large minibatch {SGD}:
  Training {ImageNet} in 1 hour}}.
\newblock {\emph{\JournalTitle{arXiv preprint arXiv:1706.02677}}}
  (\bibinfo{year}{2017}).

\bibitem{loshchilov2016sgdr}
\bibinfo{author}{Loshchilov, I.} \& \bibinfo{author}{Hutter, F.}
\newblock \bibinfo{journal}{\bibinfo{title}{{SGDR}: Stochastic gradient descent
  with warm restarts}}.
\newblock {\emph{\JournalTitle{arXiv preprint arXiv:1608.03983}}}
  (\bibinfo{year}{2016}).

\bibitem{ronneberger2015u}
\bibinfo{author}{Ronneberger, O.}, \bibinfo{author}{Fischer, P.} \&
  \bibinfo{author}{Brox, T.}
\newblock \bibinfo{title}{{U-Net}: Convolutional networks for biomedical image
  segmentation}.
\newblock In \emph{\bibinfo{booktitle}{International Conference on Medical
  Image Computing and Computer-Assisted Intervention}},
  \bibinfo{pages}{234--241} (\bibinfo{organization}{Springer},
  \bibinfo{year}{2015}).

\bibitem{cciccek20163d}
\bibinfo{author}{{\c{C}}i{\c{c}}ek, {\"O}.}, \bibinfo{author}{Abdulkadir, A.},
  \bibinfo{author}{Lienkamp, S.~S.}, \bibinfo{author}{Brox, T.} \&
  \bibinfo{author}{Ronneberger, O.}
\newblock \bibinfo{title}{{3D} {U-Net}: learning dense volumetric segmentation
  from sparse annotation}.
\newblock In \emph{\bibinfo{booktitle}{International Conference on Medical
  Image Computing and Computer-Assisted Intervention}},
  \bibinfo{pages}{424--432} (\bibinfo{organization}{Springer},
  \bibinfo{year}{2016}).

\bibitem{lee2015deeply}
\bibinfo{author}{Lee, C.-Y.}, \bibinfo{author}{Xie, S.},
  \bibinfo{author}{Gallagher, P.}, \bibinfo{author}{Zhang, Z.} \&
  \bibinfo{author}{Tu, Z.}
\newblock \bibinfo{title}{Deeply-supervised nets}.
\newblock In \emph{\bibinfo{booktitle}{Artificial Intelligence and
  Statistics}}, \bibinfo{pages}{562--570} (\bibinfo{organization}{PMLR},
  \bibinfo{year}{2015}).

\bibitem{milletari2016v}
\bibinfo{author}{Milletari, F.}, \bibinfo{author}{Navab, N.} \&
  \bibinfo{author}{Ahmadi, S.-A.}
\newblock \bibinfo{title}{{V-Net}: Fully convolutional neural networks for
  volumetric medical image segmentation}.
\newblock In \emph{\bibinfo{booktitle}{2016 Fourth International Conference on
  3D Vision (3DV)}}, \bibinfo{pages}{565--571} (\bibinfo{organization}{IEEE},
  \bibinfo{year}{2016}).

\bibitem{sudre2017generalised}
\bibinfo{author}{Sudre, C.~H.}, \bibinfo{author}{Li, W.},
  \bibinfo{author}{Vercauteren, T.}, \bibinfo{author}{Ourselin, S.} \&
  \bibinfo{author}{Jorge~Cardoso, M.}
\newblock \bibinfo{title}{Generalised {Dice} overlap as a deep learning loss
  function for highly unbalanced segmentations}.
\newblock In \emph{\bibinfo{booktitle}{International Workshop on Deep Learning
  in Medical Image Analysis}}, \bibinfo{pages}{240--248}
  (\bibinfo{organization}{Springer}, \bibinfo{year}{2017}).

\bibitem{salehi2017tversky}
\bibinfo{author}{Salehi, S. S.~M.}, \bibinfo{author}{Erdogmus, D.} \&
  \bibinfo{author}{Gholipour, A.}
\newblock \bibinfo{title}{Tversky loss function for image segmentation using
  {3D} fully convolutional deep networks}.
\newblock In \emph{\bibinfo{booktitle}{International Workshop on Machine
  Learning in Medical Imaging}}, \bibinfo{pages}{379--387}
  (\bibinfo{organization}{Springer}, \bibinfo{year}{2017}).

\bibitem{jamali2022graph}
\bibinfo{author}{Jamali, K.}, \bibinfo{author}{Kimanius, D.} \&
  \bibinfo{author}{Scheres, S.~H.}
\newblock \bibinfo{journal}{\bibinfo{title}{A graph neural network approach to
  automated model building in {cryo-EM} maps}}.
\newblock {\emph{\JournalTitle{arXiv preprint arXiv:2210.00006}}}
  (\bibinfo{year}{2022}).

\bibitem{mariani2013lddt}
\bibinfo{author}{Mariani, V.}, \bibinfo{author}{Biasini, M.},
  \bibinfo{author}{Barbato, A.} \& \bibinfo{author}{Schwede, T.}
\newblock \bibinfo{journal}{\bibinfo{title}{{lDDT}: a local superposition-free
  score for comparing protein structures and models using distance difference
  tests}}.
\newblock {\emph{\JournalTitle{Bioinformatics}}} \textbf{\bibinfo{volume}{29}},
  \bibinfo{pages}{2722--2728} (\bibinfo{year}{2013}).

\bibitem{terashi2018novo}
\bibinfo{author}{Terashi, G.} \& \bibinfo{author}{Kihara, D.}
\newblock \bibinfo{journal}{\bibinfo{title}{De novo main-chain modeling for
  {EM} maps using {MAINMAST}}}.
\newblock {\emph{\JournalTitle{Nature Communications}}}
  \textbf{\bibinfo{volume}{9}}, \bibinfo{pages}{1618} (\bibinfo{year}{2018}).

\bibitem{han2021vesper}
\bibinfo{author}{Han, X.}, \bibinfo{author}{Terashi, G.},
  \bibinfo{author}{Christoffer, C.}, \bibinfo{author}{Chen, S.} \&
  \bibinfo{author}{Kihara, D.}
\newblock \bibinfo{journal}{\bibinfo{title}{{VESPER}: global and local
  {cryo-EM} map alignment using local density vectors}}.
\newblock {\emph{\JournalTitle{Nature Communications}}}
  \textbf{\bibinfo{volume}{12}}, \bibinfo{pages}{2090} (\bibinfo{year}{2021}).

\bibitem{mukherjee2009mm}
\bibinfo{author}{Mukherjee, S.} \& \bibinfo{author}{Zhang, Y.}
\newblock \bibinfo{journal}{\bibinfo{title}{{MM-align}: a quick algorithm for
  aligning multiple-chain protein complex structures using iterative dynamic
  programming}}.
\newblock {\emph{\JournalTitle{Nucleic Acids Research}}}
  \textbf{\bibinfo{volume}{37}}, \bibinfo{pages}{e83--e83}
  (\bibinfo{year}{2009}).

\bibitem{zhang2005tm}
\bibinfo{author}{Zhang, Y.} \& \bibinfo{author}{Skolnick, J.}
\newblock \bibinfo{journal}{\bibinfo{title}{{TM-align}: a protein structure
  alignment algorithm based on the {TM-score}}}.
\newblock {\emph{\JournalTitle{Nucleic Acids Research}}}
  \textbf{\bibinfo{volume}{33}}, \bibinfo{pages}{2302--2309}
  (\bibinfo{year}{2005}).

\end{thebibliography}
\endgroup

\clearpage
\section*{Extended Data}
\setcounter{figure}{0}
\renewcommand{\figurename}{Extended Data Fig.}

\begin{figure}[!ht]
\centering
\includegraphics[width=0.85\linewidth]{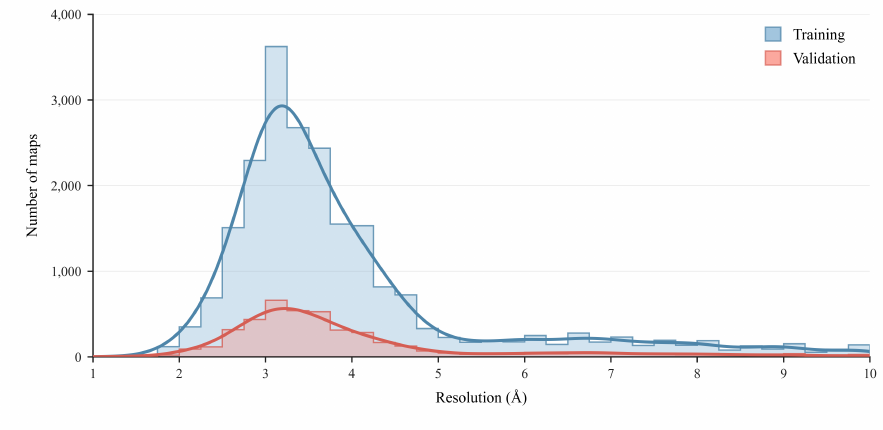}
\caption{\textbf{Resolution distributions of cryo-EM maps used for \mname\ pretraining and validation.}
Histograms show the number of maps in each 0.25~\AA{} resolution bin for the training and validation sets. Solid curves show kernel density estimates scaled to map counts.}
\label{fig:pretrain_resolution}
\end{figure}

\begin{figure}[!ht]
\centering
\includegraphics[width=\linewidth]{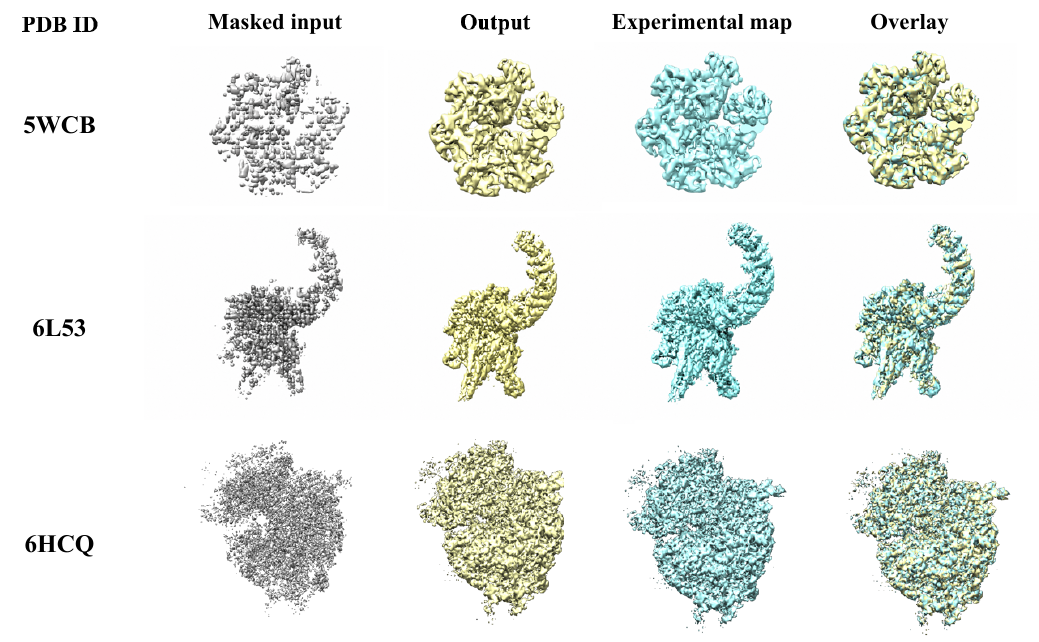}
\caption{\textbf{Masked density reconstruction by \mname.}
Rows show three representative cryo-EM maps (PDB 5WCB, 6L53 and 6HCQ, from top to bottom). From left to right, the columns show the masked input, the reconstructed density (yellow), the experimental density (cyan) and their overlay.}
\label{fig:pretrain_reconstruction}
\end{figure}
\clearpage
\makeatletter
\setlength{\@fptop}{0pt plus 0.55fil}
\makeatother

\begin{figure}[p]
\centering
\includegraphics[width=\linewidth]{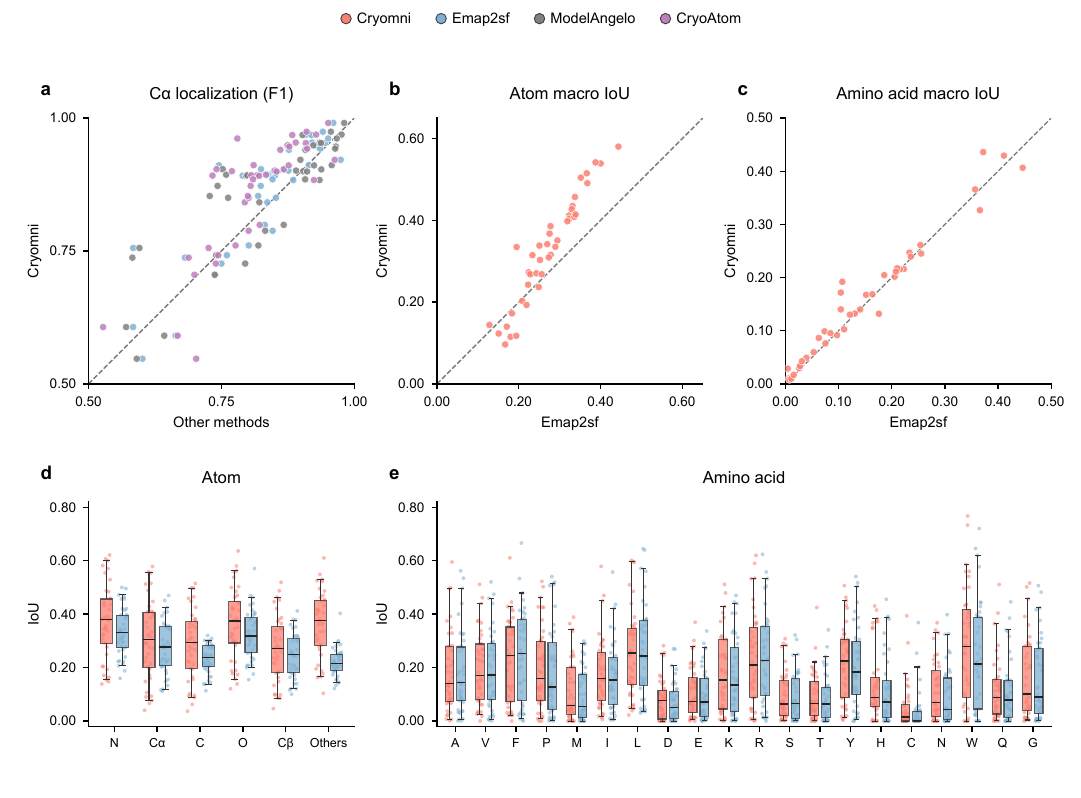}
\caption{\textbf{Atom and amino acid detection across individual maps and structural classes.}
\textbf{a,} F1 for C$\alpha$ localization by \mname, Emap2sf, ModelAngelo and CryoAtom on 40 protein maps.
\textbf{b,c,} Macro-averaged intersection over union (IoU) for \mname\ and Emap2sf, calculated across six atom classes (\textbf{b}) or 20 amino acid classes (\textbf{c}) within each map.
In \textbf{a--c}, points above the dashed diagonal indicate higher scores for \mname.
\textbf{d,e,} IoU for \mname\ and Emap2sf by atom type (\textbf{d}) and amino acid type (\textbf{e}). In all panels, each point represents one map. Boxes span the interquartile range, center lines mark medians and whiskers extend to the outermost observations within the 5th--95th percentiles.}
\label{fig:detection_extended}
\end{figure}

\begin{figure}[p]
\centering
\includegraphics[width=\linewidth]{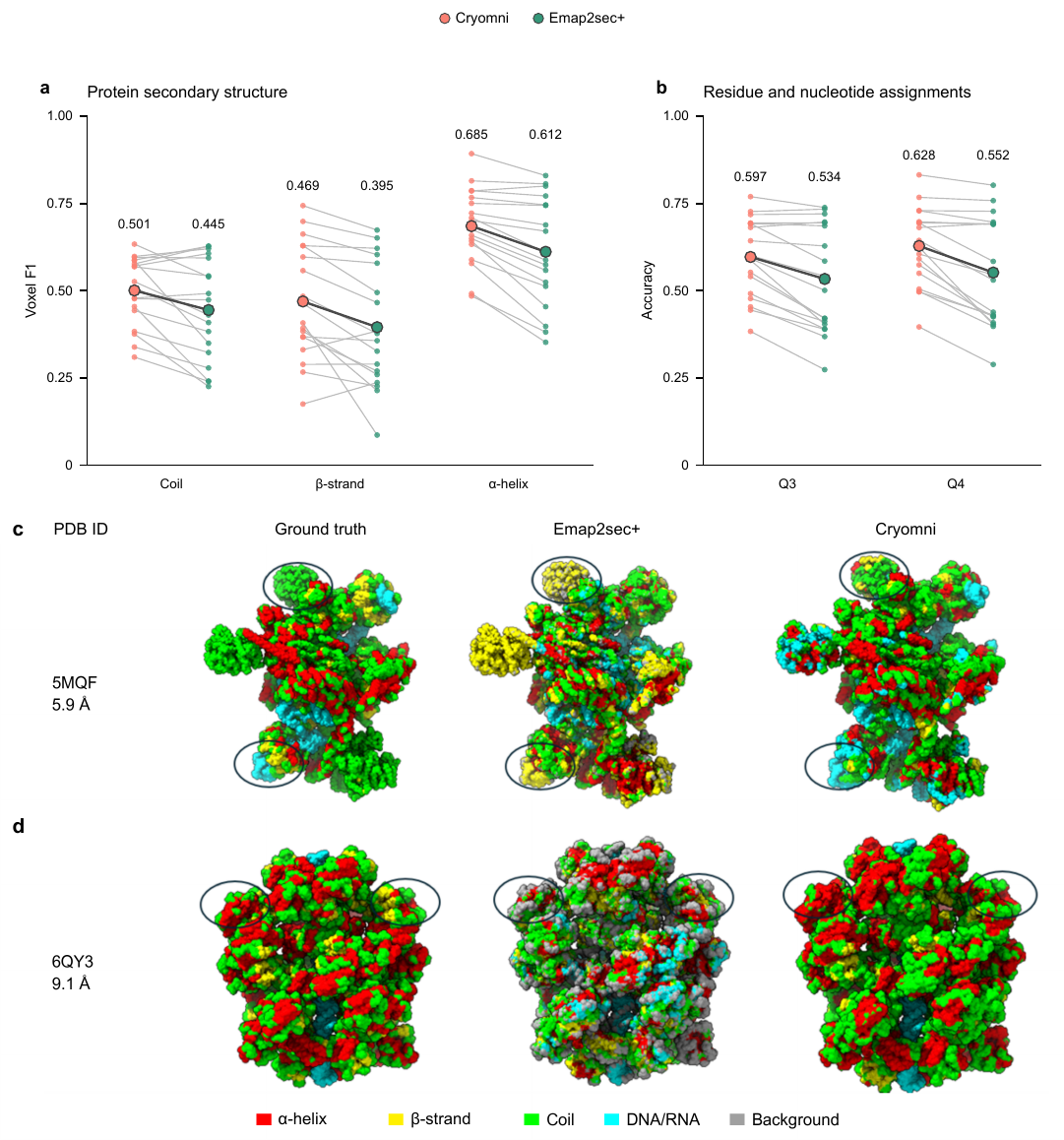}
\caption{\textbf{Protein secondary structure and nucleic acid assignments in intermediate-resolution cryo-EM maps.}
\textbf{a,} Voxel-level F1 for coil, $\beta$-strand and $\alpha$-helix on 18 protein--nucleic acid maps (5--10~\AA{}).
\textbf{b,} Q3 measures three-class assignment accuracy for protein residues. Q4 includes nucleotides, with DNA/RNA as a fourth class.
In \textbf{a,b}, gray lines connect scores for \mname\ (left) and Emap2sec+ (right) on the same map. Dark lines connect the mean scores (large points), with values shown above.
\textbf{c,} Human spliceosomal C$^{*}$ complex (\mbox{PDB-5MQF}, \mbox{EMD-3545}, 5.9~\AA{}). Circles highlight coil density (top) and RNA density (bottom).
\textbf{d,} Cas1--Cas2--Csn2--DNA filament (\mbox{PDB-6QY3}, \mbox{EMD-4671}, 9.1~\AA{}). Circles highlight $\alpha$-helical density on either side of the filament.
In \textbf{c,d}, columns show reference annotations, Emap2sec+ predictions and \mname\ predictions from left to right.}
\label{fig:ss_dnarna_extended}
\end{figure}

\begin{figure}[p]
\centering
\includegraphics[width=\linewidth]{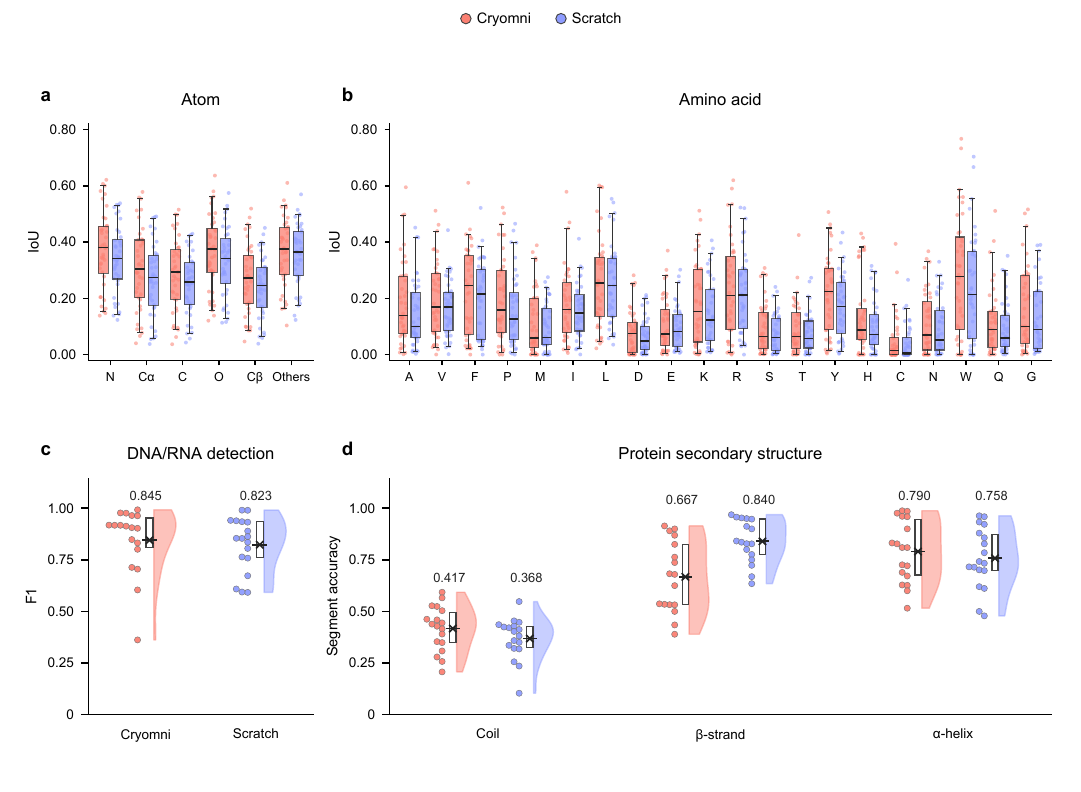}
\caption{\textbf{Effect of self-supervised pretraining on structure detection.}
Scratch denotes the \mname\ architecture trained from random initialization for each task.
\textbf{a,b,} Class-wise IoU for six atom types (\textbf{a}) and 20 amino acid types (\textbf{b}) on 40 protein maps. Boxes span the interquartile range, center lines mark medians and whiskers extend to the outermost observations within the 5th--95th percentiles.
\textbf{c,} Voxel-level F1 for DNA/RNA detection on 18 protein--nucleic acid maps.
\textbf{d,} Segment accuracy for coil, $\beta$-strand and $\alpha$-helix (18, 17 and 18 maps, respectively).
In \textbf{a--d}, each point represents one map. In \textbf{c,d}, half-violins show score distributions and white boxes span the interquartile range. Black crosses, short horizontal lines and labels indicate means.}
\label{fig:detection_pretraining}
\end{figure}

\begin{figure}[p]
\centering
\includegraphics[width=\linewidth]{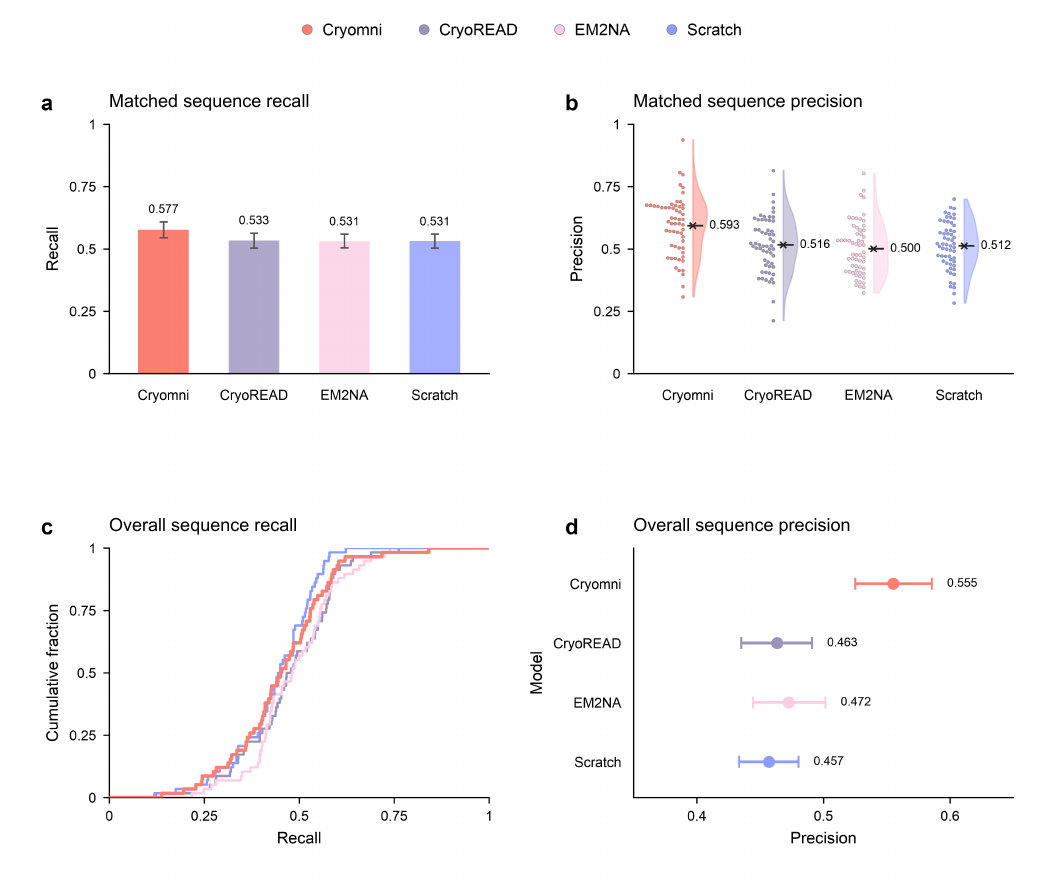}
\caption{\textbf{Matched and overall sequence precision and recall in nucleic acid models.}
Comparison of \mname, CryoREAD, EM2NA and the \mname\ architecture trained from random initialization (Scratch) on 58 cryo-EM maps.
\textbf{a,} Mean sequence recall among structurally matched reference nucleotides.
\textbf{b,} Sequence precision among structurally matched predicted nucleotides. Points represent individual maps, half-violins show score distributions and black crosses with short horizontal lines mark means.
\textbf{c,} Empirical cumulative distributions of overall sequence recall. A rightward shift indicates higher recall.
\textbf{d,} Mean overall sequence precision. Error bars in \textbf{a} and \textbf{d} indicate 95\% confidence intervals estimated from 20,000 paired bootstrap resamples of the maps.}
\label{fig:cryoread_examples}
\end{figure}

\begin{figure}[p]
\centering
\captionsetup{skip=9pt,font=tightleading}
\includegraphics[width=\linewidth]{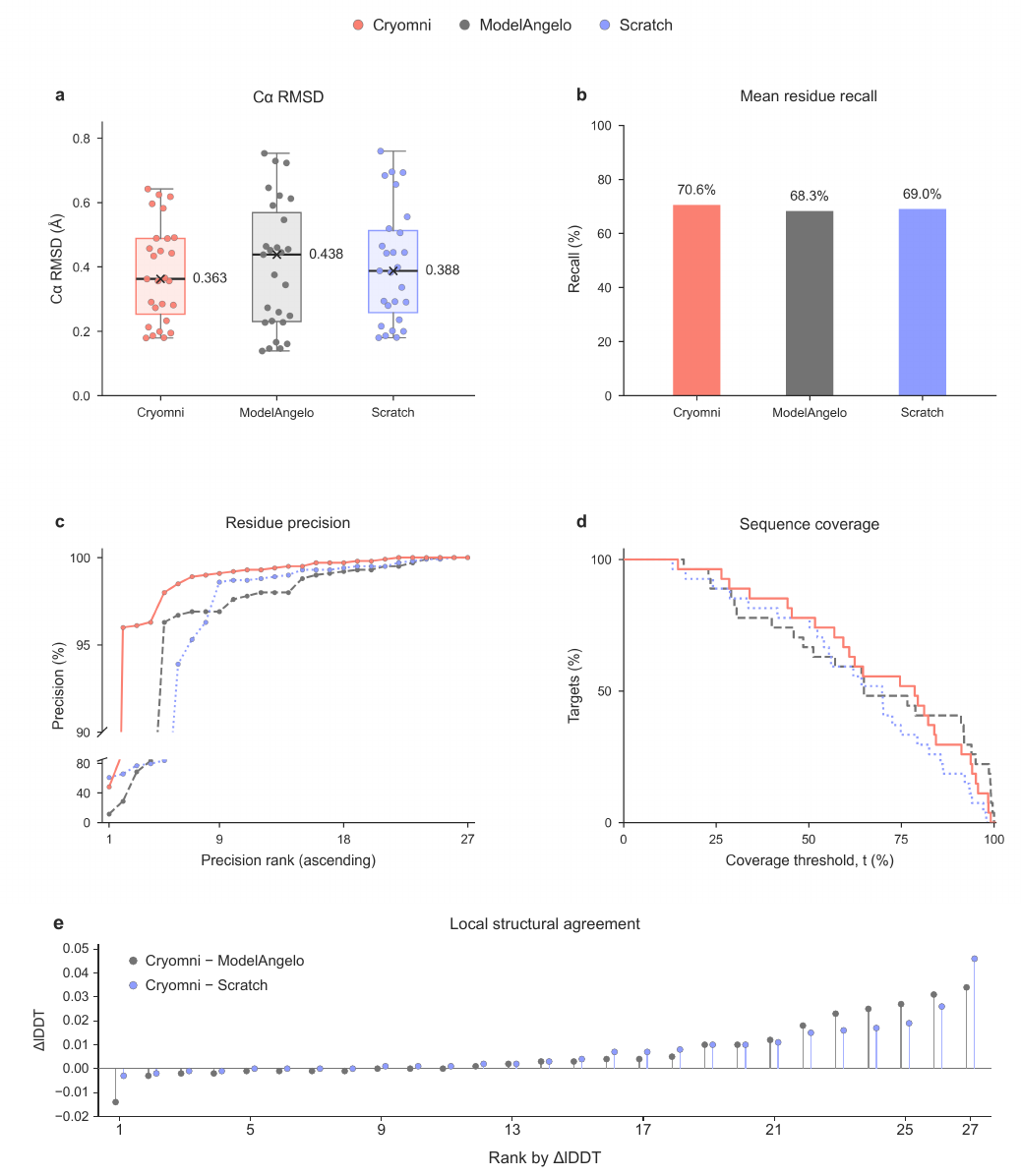}
\caption{\textbf{Geometric accuracy, residue recovery and sequence coverage in protein models.}
\mname, ModelAngelo and Scratch were evaluated on the 27 maps in Fig.~\ref{fig:modelangelo_compare}.
\textbf{a,} C$\alpha$ RMSD. Points represent maps. Box plots follow the conventions in Fig.~\ref{fig:modelangelo_compare}a.
\textbf{b,} Mean residue recall.
\textbf{c,} Residue precision ranked separately for each method. The axis break omits the 85--90\% interval, which contains no observations.
\textbf{d,} Percentage of maps with sequence coverage at or above each threshold $t$.
\textbf{e,} Per-map differences in lDDT (\mname\ minus ModelAngelo or Scratch), ranked separately for each comparison.}
\label{fig:modelangelo_extended}
\end{figure}

\begin{figure}[p]
\centering
\includegraphics[width=\linewidth]{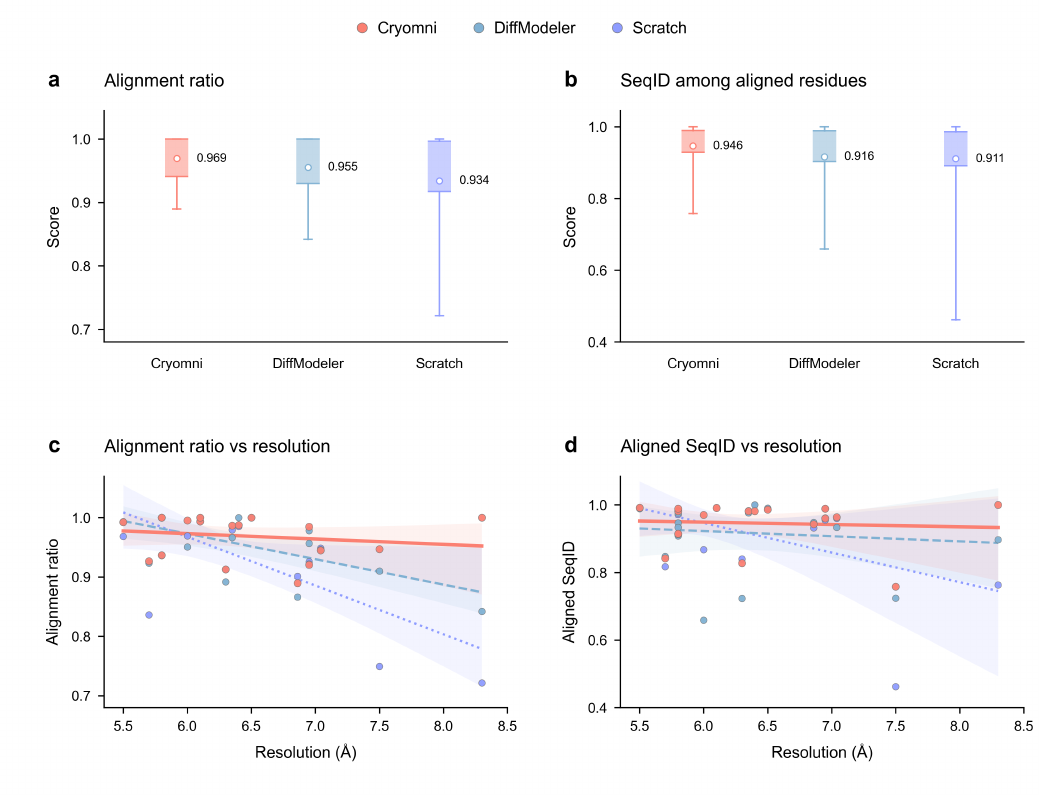}
\caption{\textbf{Alignment ratio and sequence identity in protein complex assembly.}
Comparison of \mname, DiffModeler and the \mname\ architecture trained from random initialization (Scratch) on 19 cryo-EM maps.
\textbf{a,b,} Alignment ratio (\textbf{a}) and sequence identity among aligned residues (SeqID, \textbf{b}). Boxes span the interquartile range and whiskers extend from the minimum to the maximum. White circles and adjacent labels indicate means.
\textbf{c,d,} Alignment ratio (\textbf{c}) and SeqID (\textbf{d}) as a function of map resolution. Points represent individual maps and lines show linear fits for each method. Shaded bands indicate pointwise 95\% confidence intervals for the fitted means, estimated from 20,000 paired bootstrap resamples of the maps.}
\label{fig:diffmodeler_extended}
\end{figure}

\begin{figure}[p]
\centering
\includegraphics[width=\linewidth]{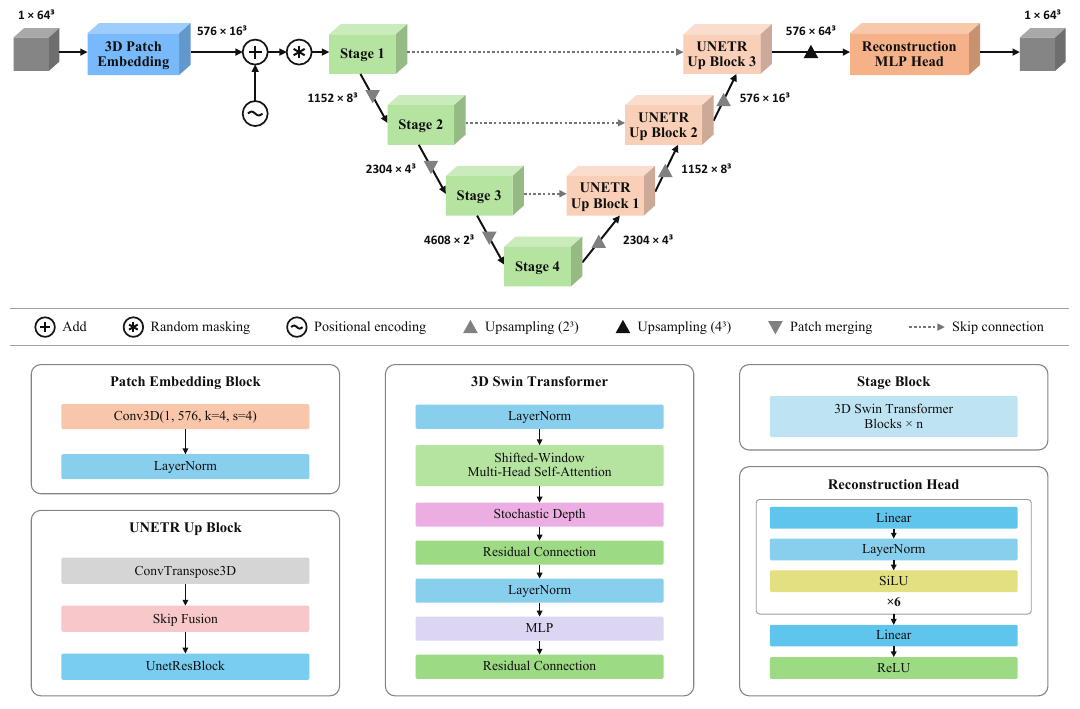}
\caption{\textbf{Architecture of \mname\ for self-supervised pretraining.}
The patch embedding layer converts a single-channel density box of $64^3$ voxels into a $16^3$ grid of 576-dimensional patch embeddings. After positional encodings are added, 75\% of the patch tokens are randomly selected and replaced with a learnable mask token.
A four-stage 3D Swin Transformer extracts features at multiple scales. UNETR-style upsampling blocks combine these features through skip connections, and a final upsampling step restores the original voxel grid.
A lightweight reconstruction head predicts the density at each voxel. During fine-tuning, a task-specific decoder replaces the reconstruction head.}
\label{fig:pretrain_architecture}
\end{figure}

\begin{figure}[p]
\centering
\includegraphics[width=\linewidth]{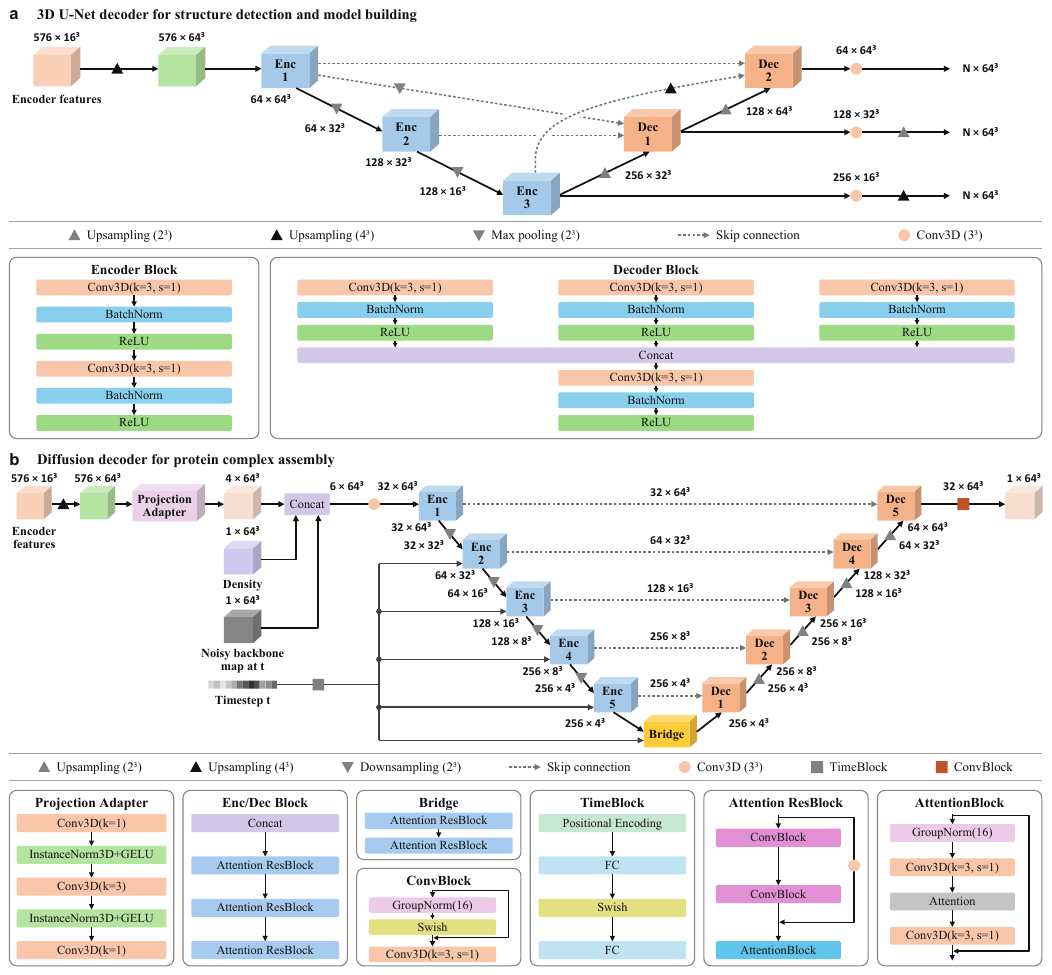}
\caption{\textbf{Task-specific decoder architectures for \mname.}
\textbf{a,} For each detection and model-building task, a randomly initialized 3D U-Net decoder is jointly fine-tuned with the pretrained \mname\ encoder.
Separate models predict atom types, amino acid types or the four structural classes (coil, $\beta$-strand, $\alpha$-helix and DNA/RNA).
For model building, the decoder predicts structural features for CryoREAD or C$\alpha$ positions for ModelAngelo.
Three outputs derived from feature maps at different spatial scales provide deep supervision.
Each output has $N$ channels on the original $64^3$ voxel grid, where $N$ depends on the task.
\textbf{b,} For protein complex assembly, encoder features are upsampled from the $16^3$ patch grid to the $64^3$ voxel grid and reduced to four conditioning channels by a projection adapter.
At diffusion step $t$, these channels are concatenated with the original density box and the noisy backbone map to form a six-channel input.
A 3D U-Net conditioned on $t$ predicts a single-channel backbone probability map.
DiffModeler uses the combined predictions from individual boxes to guide chain fitting and complex assembly.}
\label{fig:task_decoders}
\end{figure}
\end{document}